\documentclass[conference]{IEEEtran}
\IEEEoverridecommandlockouts

\usepackage{iftex}
\ifXeTeX
  \usepackage{fontspec}
\fi

\usepackage{cite}
\usepackage{amsmath,amssymb,amsfonts}
\usepackage{graphicx}
\usepackage{textcomp}
\usepackage{xcolor}
\usepackage{booktabs}
\usepackage{multirow}
\usepackage{tabularx}
\usepackage{array}
\usepackage{url}
\usepackage{hyperref}
\usepackage{orcidlink}
\usepackage{tikz}
\usetikzlibrary{arrows.meta,positioning,fit,backgrounds,calc,shapes.geometric}
\usepackage{listings}
\usepackage{float}
\usepackage{algorithm}
\usepackage{algpseudocode}

\hypersetup{hidelinks,hypertexnames=false}
\newcolumntype{Y}{>{\centering\arraybackslash}X}

\begin{document}
\raggedbottom

\title{Vision–Language Instruction Tuning for Potato Blight Classification: From Label-Blind Observation to Differential Reasoning}

\author{
\IEEEauthorblockN{
\href{mailto:haseeb.mehmood@student.oulu.fi}{Haseeb Mehmood}\IEEEauthorrefmark{1}\,\orcidlink{0009-0004-9379-1725},
\href{mailto:mourad.oussalah@oulu.fi}{Mourad Oussalah}\IEEEauthorrefmark{1},
\href{mailto:giorgia.delcioppo@helsinki.fi}{G. Del. Cioppo}\IEEEauthorrefmark{2}, and 
\href{mailto:kristiina.himanen@helsinki.fi}{K. Himanen}\IEEEauthorrefmark{2}
}
\IEEEauthorblockA{\IEEEauthorrefmark{1}\textit{Center for Machine Vision and Signal Analysis (CMVS)} \\
\textit{University of Oulu}, Oulu, Finland
}
\IEEEauthorblockA{\IEEEauthorrefmark{2}\textit{University of Helsinki, National Plant Phenotyping Infrastructure}\\
\textit{Helsinki Institute of Life Science, Biocenter Finland}, Helsinki, Finland
}
}
\maketitle
\begin{abstract}
Pretrained vision-language models can be adapted to classify potato leaf images using image--diagnosis pairs. We test whether adding generated visual observations to those pairs improves Early Blight versus Late Blight classification. We fine-tuned Gemma 4 26-a4b, Mistral Small 3.1 24B, and Qwen3.8-27B with diagnosis-only targets and with label-blind structured observations plus diagnosis. All six runs used the same image partitions and diagnosis prompt. On 466 held-out images, diagnosis-only accuracy after removing enclosing JSON fences was 97.85\%, 96.57\%, and 74.46\%, respectively. Adding structured observations reduced accuracy by 1.72, 10.09, and 18.45 percentage points, with most of the additional errors in Mistral and all additional errors in Qwen occurring on Late Blight images. Strict JSON parsing reversed the Gemma comparison because of output formatting. A five-condition Gemma ablation further compared free-form captions, grounded observations, and differential reasoning. In a separate four-model benchmark using the Stage 3 reasoning prompt, Gemma led with 92.06\% strict binary accuracy. An automated audit of 2,684 claims in 150 selected records characterized the evidence quality of the instruction corpus. Across the tested models, generated observations provided no accuracy gain after fence removal under the shared diagnosis prompt. The results characterize one seed and test split.
\end{abstract}


\section{Introduction}
Plant diseases remain a persistent threat to crop productivity and food-system resilience. Potato is economically important in northern Europe; Finland produced approximately 551,000 tonnes of potatoes in 2025 according to the Natural Resources Institute Finland (Luke) \cite{luke2026}. Late blight, caused by \textit{Phytophthora infestans}, has historically imposed control and damage costs exceeding EUR 1 billion per year in the European Union \cite{haverkort2008}. Early blight, associated primarily with \textit{Alternaria} species, is also an important disease in northern growing regions \cite{runnopaurson2015}. In parallel, pesticide reduction remains an EU policy objective: the Farm to Fork strategy announced targets to reduce the use and risk of chemical pesticides and the use of more hazardous pesticides by 50\% by 2030 \cite{ec2020}. In Finnish field-vegetable farms studied from 2003--2019, potato had the highest mean plant-protection-product use among the monitored crops, at 3.5 kg ha$^{-1}$ yr$^{-1}$ \cite{rasanen2022}. These pressures motivate accessible tools that can support symptom documentation and disease screening under field conditions.

Image-based plant-disease recognition has often been evaluated on controlled datasets such as PlantVillage \cite{hughes2015}. High in-distribution accuracy does not, by itself, establish field robustness. Mohanty \textit{et al.} reported strong PlantVillage performance but substantially weaker accuracy on images collected from different sources, illustrating the practical importance of domain shift \cite{mohanty2016}. Modern potato-specific systems likewise report high test-set performance on curated datasets \cite{pineda2024,arshad2023}, while newer field collections such as the Irish Potato Imagery dataset explicitly introduce variable lighting, viewpoints, backgrounds, and expert label validation \cite{laizer2025}.

Large multimodal models (LMMs) offer a different interface: they can map images to structured descriptions and language-level reasoning rather than only class scores. Foundational vision-language work such as CLIP and ALIGN established transferable image-text representations \cite{radford2021,jia2021}, while LLaVA demonstrated multimodal visual instruction tuning \cite{liu2023}. Agriculture-specific systems now include PLLaMa for plant-science language modeling \cite{yang2024}, GPT-assisted agricultural diagnosis pipelines \cite{qing2023}, Agri-LLaVA for pests and diseases \cite{wang2024}, and PotatoGPT-style multimodal potato disease systems \cite{zhu2025potato}. 
\textbf{Gaps in Previous Studies:} Current automated potato disease systems often fall short in practical field deployments. Standard single-label convolutional or Vision Transformer (ViT) architectures output rigid class probabilities without verifiable visual rationales, making their diagnostic processes opaque to end-users. Vision-language models can generate findings that fit a disease label despite lacking image support. We call this pattern finding inversion. Furthermore, models trained predominantly on controlled laboratory backgrounds exhibit drastic domain collapse when transferred to uncurated \textit{in-situ} canopies. For instance, in preliminary CropCare probes, a hybrid classifier's accuracy dropped precipitously from 99.27\% in-distribution to 16.75\% on a field development probe, highlighting the critical need for robust visual grounding.

\textbf{Research Questions:}
\begin{enumerate}
    \item \textbf{RQ1:} How accurately can pretrained vision-language models distinguish Early Blight from Late Blight using the available image--diagnosis pairs?
    \item \textbf{RQ2:} How does adding label-blind structured observations to diagnosis targets affect classification accuracy, class recall, and JSON compliance within each model?
    \item \textbf{RQ3:} How does the effect of structured supervision vary across the tested models, and how do free-form descriptions, grounded observations, and differential reasoning compare in the more detailed Gemma ablation?
\end{enumerate}

We contribute a pipeline that separates label-blind visual observation, visual grounding, and label-conditioned reasoning, along with a risk-targeted audit of the resulting instruction corpus. The main experiment compares diagnosis-only and structured-observation targets within three models on a common split. The five-condition Gemma experiment compares a wider range of training targets, and the strict and fence-removed scores show how output formatting affects measured performance. A four-model Stage 3 benchmark evaluates the full evidence-bound targets under a prompt that elicits diagnostic reasoning.

\section{Related Work}

\begin{table*}[t]
\centering
\caption{Representative related approaches and the distinction targeted by this work. ``Structured evidence'' denotes explicit intermediate image-grounded fields rather than only a free-form explanation.}
\label{tab:related}
\setlength{\tabcolsep}{5pt}
\begin{tabularx}{0.94\textwidth}{>{\raggedright\arraybackslash}Xcccc}
\toprule
\textbf{Approach} & \textbf{Multimodal / VLM} & \textbf{Agricultural disease} & \textbf{Structured evidence} & \textbf{Label-blind visual extraction} \\
\midrule
PlantVillage CNN studies \cite{mohanty2016} & -- & \checkmark & -- & -- \\
PLDPNet \cite{arshad2023} & -- & \checkmark & -- & -- \\
GPT+YOLOPC \cite{qing2023} & \checkmark & \checkmark & partial & -- \\
Agri-LLaVA \cite{wang2024} & \checkmark & \checkmark & -- & -- \\
Potato multimodal AI+LLM \cite{zhu2025potato} & \checkmark & \checkmark & partial & -- \\
\textbf{Evidence-bound pipeline (ours)} & \checkmark & \checkmark & \checkmark & \checkmark \\
\bottomrule
\end{tabularx}
\end{table*}

\subsection{Plant-Disease Classification, Domain Shift, and Dataset Limitations}
PlantVillage helped establish image-based plant-disease classification as a benchmark problem \cite{hughes2015}. Subsequent convolutional and hybrid architectures have reported high held-out performance on potato disease datasets. Pineda Medina \textit{et al.} reported a MobileNetV2-based mobile application for potato crop diseases \cite{pineda2024}. PLDPNet combines segmentation, deep feature fusion, and transformer-style classification for potato leaf disease prediction \cite{arshad2023}. Such results are valuable, but controlled or dataset-specific accuracy should not be interpreted as field-domain generalization. Cross-source degradation has been documented in plant-disease recognition \cite{mohanty2016}, motivating evaluation on realistic field imagery.

PlantVillage includes detached leaves photographed against plain backgrounds \cite{hughes2015}. These images provide little information about canopy context, stems, or petioles. In our annotation review, some dry leaves also lacked visible water-soaked lesion margins, a feature associated with late blight \cite{uconnblight}. Image quality can further limit which symptoms are visible.

The Irish Potato Imagery dataset addresses part of the background gap with 58,709 images collected from smallholder farms in Tanzania under varying illumination, angle, and background conditions; plant pathologists were used to validate the labels \cite{laizer2025}. However, this dataset introduces its own real-world capture challenges. In our sample, some images were tightly cropped or varied in framing and focal distance. Additionally, intense solar glare versus deep intra-canopy shadowing distorts lesion perimeter segmentation. Our use of heterogeneous public-source imagery is motivated by the need to expose models to this varied visual reality rather than homogeneous or low-fidelity laboratory conditions.

\subsection{Visual Difficulties in Differentiating Early and Late Blight}
Beyond dataset artifacts, the intrinsic morphological overlap between potato diseases severely complicates automated field diagnosis. 
\begin{itemize}
    \item \textbf{Early Blight (\textit{Alternaria solani}):} Dark lesions often develop concentric rings and may be surrounded by yellow tissue. Symptoms often begin on older leaves \cite{uconnblight}.
    \item \textbf{Late Blight (\textit{Phytophthora infestans}):} Lesions can expand rapidly and have water-soaked margins. Under humid conditions, white sporulation may be visible on the underside of leaves \cite{uconnblight}.
    \item \textbf{Photographic ambiguity:} In the images we reviewed, coalescing necrosis, drying, glare, and occlusion could obscure the lesion margins and surface details used to distinguish the two diseases.
\end{itemize}

\subsection{Vision-Language Models in Agriculture}
Vision-language representation learning provides mechanisms for connecting visual patterns with language semantics \cite{radford2021,jia2021}. LLaVA showed that visual instruction tuning can support open-ended multimodal interactions \cite{liu2023}. Within agriculture, PLLaMa was trained on more than 1.5 million plant-science articles, although it is primarily a language model rather than an image-grounded diagnostic system \cite{yang2024}. Qing \textit{et al.} combined a lightweight detector with GPT-4 for agricultural diagnosis \cite{qing2023}. Agri-LLaVA introduced a large agricultural multimodal instruction dataset covering more than 221 pests and diseases \cite{wang2024}. Zhu \textit{et al.} proposed a multimodal AI and LLM system for potato disease detection and prevention, demonstrating that multimodal reasoning is already relevant to potato pathology \cite{zhu2025potato}.

To directly address these visual ambiguities and domain shifts, our work shifts the supervision design. By employing a multi-stage evidence-bound supervision pipeline, our central objective is to prevent the reference class from directly determining the visual description that will later supervise the student model. The system therefore separates (i) label-blind observation extraction, (ii) image-grounded evidence curation, and (iii) target-conditioned reasoning-record construction. This structured approach is designed to address limitations associated with heterogeneous datasets and ambiguous disease morphology.

\subsection{Structured Generation and Parameter-Efficient Tuning}
The observation stage uses constrained JSON generation so that schema compliance is enforced independently of semantic correctness. XGrammar provides grammar-constrained structured generation \cite{dong2024}; vLLM is used for high-throughput inference \cite{kwon2023}. Downstream adaptation uses low-rank adapters (LoRA) \cite{hu2022}; QLoRA is relevant to the broader parameter-efficient fine-tuning design space, although the final Qwen3.8 run reported here used BF16 LoRA rather than 4-bit QLoRA \cite{dettmers2023}.

\section{Methodology}

\subsection{Design Objective}
The pipeline is designed around one separation principle: \emph{visual evidence should be generated before it is asked to justify a disease label}. Figure~\ref{fig:pipeline} summarizes the three stages. Stage 1 is strictly label-blind. Stage 2 checks the Stage-1 claims against the image using a different multimodal model. Stage 3 receives the curated evidence and the reference class to construct a supervised reasoning target; because the class is intentionally present at this stage, Stage 3 is not treated as an independent diagnostic prediction or a label-quality oracle. Independent diagnosis is evaluated only when a fine-tuned model predicts held-out test images without receiving their reference labels.

\subsection{Dataset Construction}

\begin{table*}[t]
\centering
\small
\caption{Comparative summary of public benchmarks and on-site field datasets used in this work.}
\label{tab:datasets}
\setlength{\tabcolsep}{4.5pt}
\renewcommand{\arraystretch}{1.2}
\begin{tabularx}{\textwidth}{>{\raggedright\arraybackslash}p{2.6cm} >{\raggedright\arraybackslash}p{2.4cm} c >{\raggedright\arraybackslash}p{3.2cm} X >{\raggedright\arraybackslash}X}
\toprule
\textbf{Dataset} & \textbf{Setting / Domain} & \textbf{Count} & \textbf{Classes Covered} & \textbf{Capture Conditions / Lighting} & \textbf{Core Limitations} \\
\midrule
PlantVillage \cite{hughes2015} & Controlled laboratory / Studio & $\sim$3,800* & Healthy, Early Blight, Late Blight & Detached leaves on grey/solid backing; uniform artificial diffuse lighting & Lack of canopy context; dry specimens may obscure water-soaked margins; low resolution. \\
\midrule
Irish Potato \cite{laizer2025} & Smallholder farms (Tanzania) / \textit{in-situ} field & 58,709 & Healthy, Early Blight, Late Blight & Handheld mobile cameras; uncurated field backgrounds; direct sun and shade & High proportion of extreme close-ups/crops; lens distortion; single-angle perspectives; sensor noise. \\
\midrule
Swedish Field Probe (On-site) & Commercial farms (Sweden) / \textit{in-situ} field & 203 & Early Blight, Late Blight & Handheld mobile sensors; ambient morning dew, direct sunlight, deep canopy shade & Limited sample size; serves strictly as an OOD development probe rather than a large-scale training set. \\
\midrule
\textbf{Curated Corpus (Ours)} & Multi-source filtered \& deduplicated & 4,890 & Early Blight (2,463), Late Blight (2,427) & Hybrid controlled and \textit{in-situ} field conditions across diverse lighting & Requires multi-stage LLM/VLM generation pipeline for schema alignment and evidence grounding. \\
\midrule
\textbf{Held-Out Benchmark} & Multi-source isolated test split & 466 & Early Blight (247), Late Blight (219) & Representative field and curated captures with diverse lesion severities & Binary classification only; strictly excludes healthy foliage and co-infection states. \\
\bottomrule
\multicolumn{6}{@{}p{\linewidth}@{}}{\footnotesize *While public source datasets (e.g., PlantVillage) include healthy leaves, healthy foliage was strictly excluded from our study. Data generation, instruction fine-tuning, and evaluation use only Early Blight and Late Blight specimens.}
\end{tabularx}
\end{table*}

To systematically address the failure modes of standard image-label learning, the experimental data was curated from both established public benchmarks and a dedicated on-site field collection. Datasets were categorized into public benchmark data for broad foundational representation and an on-site development probe for out-of-distribution (OOD) stress testing.

\subsubsection{Public Benchmarks and Corpus Curation}
Public data sources were leveraged to assemble the primary instruction-tuning corpus and downstream test benchmark:
\begin{itemize}
    \item \textbf{PlantVillage \cite{hughes2015}:} Serves as a controlled laboratory baseline. It provides high-contrast, segmented leaf imagery against uniform grey and neutral backgrounds. While useful for establishing baseline visual representations of early-stage fungal necrosis and chlorosis, its simplified backgrounds and detached-leaf setup lack realistic agricultural noise.
    \item \textbf{Irish Potato Imagery Dataset \cite{laizer2025}:} Sourced from smallholder potato farms in Tanzania, introducing authentic \textit{in-situ} conditions. These images feature uncurated field backgrounds, varying canopy depths, complex inter-plant shadowing, variable leaf orientations, and real-world mobile capture artifacts, with expert-validated annotations.
\end{itemize}

\textbf{Filtering and Deduplication Protocol:} Raw public collections often contain substantial data duplication, including synthetic augmentations (affine transforms, color jittering, and artificial flipping) and repetitive burst captures of the same leaf. To construct our primary corpus, we applied an automated deduplication protocol based on perceptual hashing (pHash) and visual feature clustering, followed by manual verification. Images exhibiting near-identical lesion geometries, synthetic transformations, or severe sensor blurring were systematically culled. 

The resulting curated instruction corpus comprises \textbf{4,890} Stage-3 evidence-bound instruction records spanning two confirmed disease classes: Early Blight (\textit{Alternaria solani}, 2,463 records) and Late Blight (\textit{Phytophthora infestans}, 2,427 records). Crucially, healthy leaves were strictly excluded across all experimental phases: no healthy foliage was used in data generation, instruction synthesis, multimodal fine-tuning, or held-out evaluation. The entire study is dedicated specifically to resolving the clinically demanding, fine-grained pathological differentiation between these two destructive foliar blights.

From the deduplicated public pool, an untouched, held-out binary benchmark of \textbf{466} images was partitioned for downstream evaluation, consisting of 247 Early Blight and 219 Late Blight samples. This test set was strictly isolated from prompt engineering, instruction generation, model fine-tuning, and early-stopping decisions. Because healthy leaves were excluded across all training and evaluation stages, the benchmark measures strict binary discriminative performance under high morphological ambiguity.

\subsubsection{On-Site Swedish Field Dataset}
To evaluate cross-domain robustness under realistic Northern European agricultural conditions, an on-site field dataset was collected from commercial potato fields in Sweden during the growing season.

\textbf{Acquisition Protocol and In-Situ Conditions:} Unlike static laboratory benchmarks, this collection was gathered \textit{in-situ} by agronomists using handheld mobile sensors (commercial smartphones and portable cameras). The capture protocol explicitly retained natural environmental complexities:
\begin{enumerate}
    \item \textit{Microclimatic artifacts}: High ambient morning dew, surface moisture, and water droplets on the leaf cuticle that mimic or obscure early water-soaked late blight lesions.
    \item \textit{Dynamic illumination}: Direct midday solar glare, fluctuating cloud cover, and deep intra-canopy shadowing.
    \item \textit{Canopy architecture}: Overlapping foliage, natural leaf occlusion, soil reflectance, weed interference, and variable sensor-to-canopy distances.
\end{enumerate}
All samples were labeled and validated through multi-expert consensus by agricultural pathologists.

\textbf{Role as an OOD Stress Probe:} This collection yielded a dedicated 203-image development probe. During initial model exploration, a competitive baseline classifier combining a convolutional backbone with a Vision Transformer (CNN/ViT hybrid) achieved an in-distribution evaluation accuracy of 99.27\% on controlled benchmarks. However, when deployed on this 203-image Swedish field probe, its diagnostic accuracy collapsed to 16.75\%. This severe degradation is consistent with sensitivity to domain-specific visual cues and motivated the evidence-bound pipeline. Because this dataset directly informed our methodological design, it is treated strictly as an exploratory development probe rather than a held-out test split.

Table~\ref{tab:datasets} summarizes the characteristics, capture environments, and operational limitations of all datasets utilized in this study.

\subsection{Stage 1: Visual Observation (Extraction)}
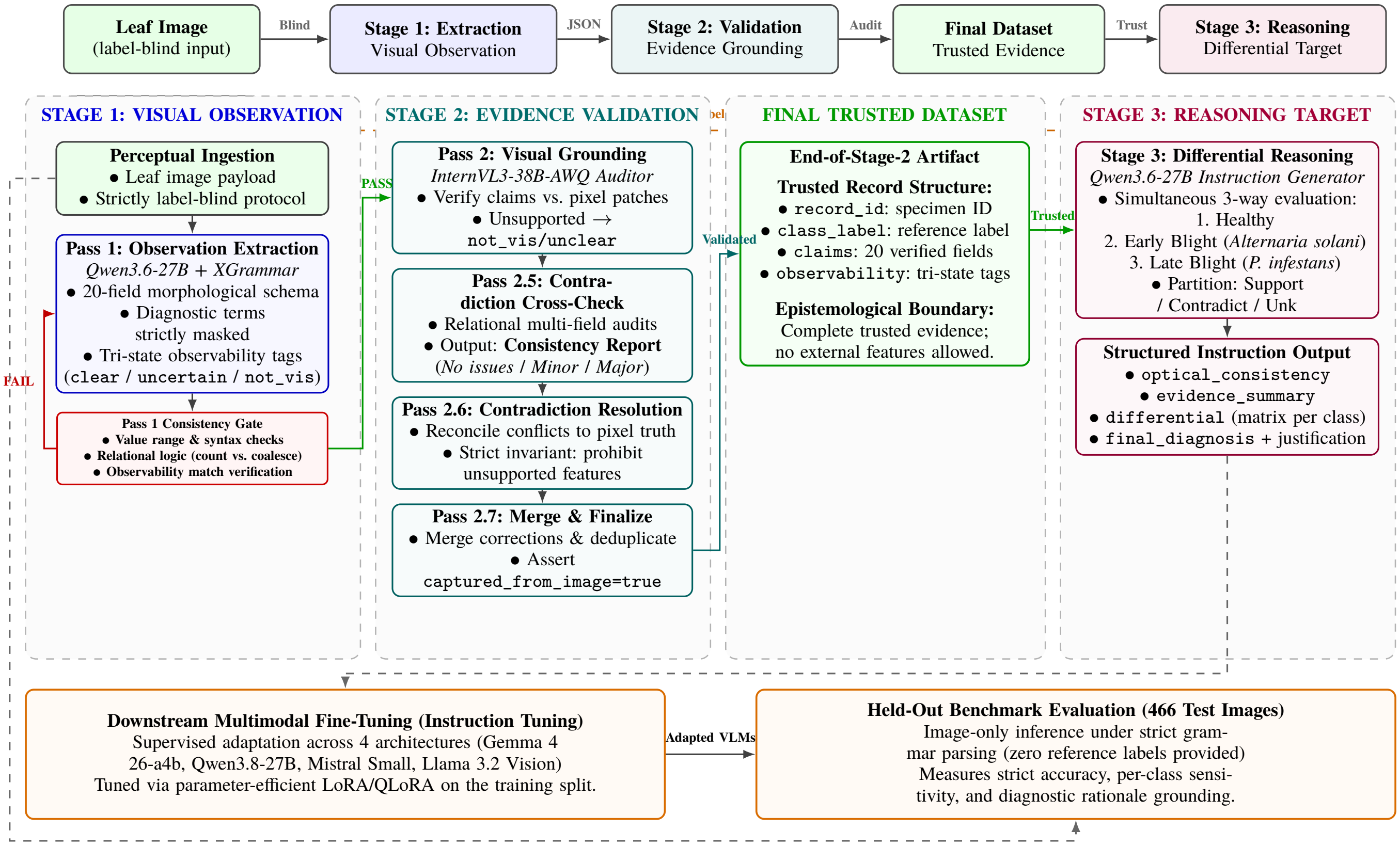
\begin{figure*}[t]
\centering
\resizebox{0.99\textwidth}{!}{%
\begin{tikzpicture}[
  x=1mm, y=1mm,
  font=\sffamily\footnotesize,
  ovbox/.style={draw=black!70, rounded corners=3pt, align=center, fill=white, inner sep=2.5pt, font=\scriptsize, line width=0.6pt, minimum height=9mm},
  box/.style={draw=black!75, rounded corners=3pt, align=center, fill=white, inner sep=2.5pt, font=\scriptsize, line width=0.6pt},
  arr/.style={-{Latex[length=1.6mm]}, line width=0.6pt, draw=black!75},
  darr/.style={-{Latex[length=1.6mm]}, dashed, line width=0.6pt, draw=black!60},
  s1box/.style={draw=blue!75!black, fill=blue!3, rounded corners=3pt, align=center, inner sep=2.5pt, font=\scriptsize, line width=0.6pt},
  s2box/.style={draw=teal!75!black, fill=teal!3, rounded corners=3pt, align=center, inner sep=2.0pt, font=\scriptsize, line width=0.6pt},
  s3box/.style={draw=purple!75!black, fill=purple!3, rounded corners=3pt, align=center, inner sep=2.5pt, font=\scriptsize, line width=0.6pt},
  gatebox/.style={draw=red!80!black, fill=red!4, rounded corners=2pt, align=center, font=\tiny\bfseries, inner sep=2.2pt, line width=0.6pt},
  databox/.style={draw=green!60!black, fill=green!4, rounded corners=3pt, align=center, font=\scriptsize, inner sep=2.8pt, line width=0.7pt},
  studbox/.style={draw=orange!85!black, fill=orange!4, rounded corners=3pt, align=center, font=\scriptsize, inner sep=2.8pt, line width=0.7pt, minimum height=17mm},
  secbanner/.style={draw=black!30, fill=black!1.5, rounded corners=4pt, dashed, line width=0.5pt}
]

% ==================== 1. TOP OVERVIEW ROW (y=0 to -8) ====================
% Two separate inputs: Leaf Image (to Stage 1) and Reference Label (bypasses to Stage 3)
\node[ovbox, fill=green!10, text width=24mm, anchor=north west] (ov_img) at (2, 0) {\textbf{Leaf Image}\\(label-blind input)};
\node[ovbox, fill=orange!12, text width=24mm, anchor=north west] (ov_label) at (2, -12) {\textbf{Reference Label}\\(not visual evidence)};
\node[ovbox, fill=blue!8, text width=28mm, anchor=north west] (ov_s1) at (37, 0) {\textbf{Stage 1: Extraction}\\Visual Observation};
\node[ovbox, fill=teal!8, text width=28mm, anchor=north west] (ov_s2) at (74, 0) {\textbf{Stage 2: Validation}\\Evidence Grounding};
\node[ovbox, fill=green!8, text width=26mm, anchor=north west] (ov_data) at (111, 0) {\textbf{Final Dataset}\\Trusted Evidence};
\node[ovbox, fill=purple!8, text width=28mm, anchor=north west] (ov_s3) at (146, 0) {\textbf{Stage 3: Reasoning}\\Differential Target};

\draw[arr] (ov_img.east) -- node[above, font=\tiny\bfseries, text=black!60]{Blind} (ov_s1.west);
\draw[arr] (ov_s1.east) -- node[above, font=\tiny\bfseries, text=black!60]{JSON} (ov_s2.west);
\draw[arr] (ov_s2.east) -- node[above, font=\tiny\bfseries, text=black!60]{Audit} (ov_data.west);
\draw[arr] (ov_data.east) -- node[above, font=\tiny\bfseries, text=black!60]{Trust} (ov_s3.west);
% Reference label bypasses Stages 1 & 2 and routes directly to Stage 3
\draw[darr, draw=orange!80!black] (ov_label.east) -- ++(130, 0) node[above, pos=0.5, font=\tiny\bfseries, text=orange!80!black]{Label only at Stage 3} -- (ov_s3.south |- ov_label.east);

% ==================== 2. COLUMN 1: STAGE 1 (x=-3 to 41, y=-12 to -86) ====================
\node[secbanner, minimum width=44mm, minimum height=74mm, anchor=north west] at (-3, -12) {};
\node[font=\bfseries\scriptsize, text=blue!85!black] at (19, -14.5) {STAGE 1: VISUAL OBSERVATION};

\node[box, fill=green!8, text width=34mm, anchor=north] (s1_input) at (19, -18) {%
  \textbf{Perceptual Ingestion}\\
  $\bullet$ Leaf image payload\\
  $\bullet$ Strictly label-blind protocol
};

\node[s1box, text width=34mm, below=2.4mm of s1_input] (s1_p1) {%
  \textbf{Pass 1: Observation Extraction}\\
  \textit{Qwen3.6-27B + XGrammar}\\
  $\bullet$ 20-field morphological schema\\
  $\bullet$ Diagnostic terms strictly masked\\
  $\bullet$ Tri-state observability tags\\
  (\texttt{clear} / \texttt{uncertain} / \texttt{not\_vis})
};

\node[gatebox, text width=34mm, below=2.4mm of s1_p1] (s1_gate) {%
  \textbf{Pass 1 Consistency Gate}\\
  $\bullet$ Value range \& syntax checks\\
  $\bullet$ Relational logic (count vs.\ coalesce)\\
  $\bullet$ Observability match verification
};

\draw[arr] (s1_input.south) -- (s1_p1.north);
\draw[arr] (s1_p1.south) -- (s1_gate.north);
\draw[arr, draw=red!75!black] (s1_gate.west) -- ++(-1.6, 0) |- node[pos=0.25, left, font=\tiny\bfseries, text=red!75!black]{FAIL} (s1_p1.west);

% ==================== 3. COLUMN 2: STAGE 2 (x=43 to 87, y=-12 to -86) ====================
\node[secbanner, minimum width=44mm, minimum height=74mm, anchor=north west] at (43, -12) {};
\node[font=\bfseries\scriptsize, text=teal!85!black] at (65, -14.5) {STAGE 2: EVIDENCE VALIDATION};

\node[s2box, text width=38mm, anchor=north] (s2_p2) at (65, -18) {%
  \textbf{Pass 2: Visual Grounding}\\
  \textit{InternVL3-38B-AWQ Auditor}\\
  $\bullet$ Verify claims vs.\ pixel patches\\
  $\bullet$ Unsupported $\rightarrow$ \texttt{not\_vis/unclear}
};

\node[s2box, text width=38mm, below=1.8mm of s2_p2] (s2_p25) {%
  \textbf{Pass 2.5: Contradiction Cross-Check}\\
  $\bullet$ Relational multi-field audits\\
  $\bullet$ Output: \textbf{Consistency Report}\\
  (\textit{No issues} / \textit{Minor} / \textit{Major})
};

\node[s2box, text width=38mm, below=1.8mm of s2_p25] (s2_p26) {%
  \textbf{Pass 2.6: Contradiction Resolution}\\
  $\bullet$ Reconcile conflicts to pixel truth\\
  $\bullet$ Strict invariant: prohibit unsupported features
};

\node[s2box, text width=38mm, below=1.8mm of s2_p26] (s2_p27) {%
  \textbf{Pass 2.7: Merge \& Finalize}\\
  $\bullet$ Merge corrections \& deduplicate\\
  $\bullet$ Assert \texttt{captured\_from\_image=true}
};

\draw[arr] (s2_p2.south) -- (s2_p25.north);
\draw[arr] (s2_p25.south) -- (s2_p26.north);
\draw[arr] (s2_p26.south) -- (s2_p27.north);
\draw[arr, draw=green!60!black] (s1_gate.east) -- ++(4.5, 0) |- node[pos=0.75, above, font=\tiny\bfseries, text=green!60!black]{PASS} (s2_p2.west);

% ==================== 4. COLUMN 3: FINAL DATASET (x=89 to 131, y=-12 to -86) ====================
\node[secbanner, minimum width=42mm, minimum height=74mm, anchor=north west] at (89, -12) {};
\node[font=\bfseries\scriptsize, text=green!60!black] at (110, -14.5) {FINAL TRUSTED DATASET};

\node[databox, text width=36mm, anchor=north] (final_data) at (110, -18) {%
  \textbf{End-of-Stage-2 Artifact}\\[1.2mm]
  \textbf{Trusted Record Structure:}\\
  $\bullet$ \texttt{record\_id}: specimen ID\\
  $\bullet$ \texttt{class\_label}: reference label\\
  $\bullet$ \texttt{claims}: 20 verified fields\\
  $\bullet$ \texttt{observability}: tri-state tags\\[2mm]
  \textbf{Epistemological Boundary:}\\
  Complete trusted evidence;\\
  no external features allowed.
};

\draw[arr, draw=teal!80!black] (s2_p27.east) -- ++(3.5, 0) |- node[pos=0.75, above, font=\tiny\bfseries, text=teal!80!black]{Validated} (final_data.west);

% ==================== 5. COLUMN 4: STAGE 3 (x=133 to 177, y=-12 to -86) ====================
\node[secbanner, minimum width=44mm, minimum height=74mm, anchor=north west] at (133, -12) {};
\node[font=\bfseries\scriptsize, text=purple!85!black] at (155, -14.5) {STAGE 3: REASONING TARGET};

\node[s3box, text width=38mm, anchor=north] (s3_reason) at (155, -18) {%
  \textbf{Stage 3: Differential Reasoning}\\
  \textit{Qwen3.6-27B Instruction Generator}\\
  $\bullet$ Simultaneous 3-way evaluation:\\
  \phantom{--} 1. Healthy\\
  \phantom{--} 2. Early Blight (\textit{Alternaria solani})\\
  \phantom{--} 3. Late Blight (\textit{P. infestans})\\
  $\bullet$ Partition: Support / Contradict / Unk
};

\node[s3box, text width=38mm, below=2.5mm of s3_reason] (s3_output) {%
  \textbf{Structured Instruction Output}\\
  $\bullet$ \texttt{optical\_consistency}\\
  $\bullet$ \texttt{evidence\_summary}\\
  $\bullet$ \texttt{differential} (matrix per class)\\
  $\bullet$ \texttt{final\_diagnosis} + justification
};

\draw[arr, draw=green!60!black] (final_data.east |- s3_reason.west) -- node[above, font=\tiny\bfseries, text=green!60!black]{Trusted} (s3_reason.west);
\draw[arr] (s3_reason.south) -- (s3_output.north);

% ==================== 6. ROW 3: DOWNSTREAM TUNING & EVAL (y=-90 to -105) ====================
\node[studbox, text width=82mm, anchor=north west] (down_train) at (-3, -90) {%
  \textbf{Downstream Multimodal Fine-Tuning (Instruction Tuning)}\\
  Supervised adaptation across 4 architectures (Gemma 4 26-a4b, Qwen3.8-27B, Mistral Small, Llama 3.2 Vision)\\
  Tuned via parameter-efficient LoRA/QLoRA on the training split.
};

\node[studbox, text width=82mm, anchor=north west] (down_eval) at (93, -90) {%
  \textbf{Held-Out Benchmark Evaluation (466 Test Images)}\\
  Image-only inference under strict grammar parsing (zero reference labels provided)\\
  Measures strict accuracy, per-class sensitivity, and diagnostic rationale grounding.
};

\draw[darr] (s3_output.south) -- (155, -88) -| (down_train.north);
\draw[arr] (down_train.east) -- node[above, font=\tiny\bfseries]{Adapted VLMs} (down_eval.west);
\draw[darr] (s1_input.west) -- (-5, 0 |- s1_input.west) -- (-5, -110) -| (down_eval.south);

\end{tikzpicture}%
}
\caption{Comprehensive multi-pass evidence-bound instruction generation and evaluation architecture. Stage~1 executes strictly label-blind observation extraction via Qwen3.6-27B with XGrammar constrained decoding and an internal consistency gate. Stage~2 executes an adversarial cross-model visual audit via InternVL3-38B-AWQ across grounding, contradiction cross-checking, resolution, and finalization, producing a bounded trusted evidence record. Stage~3 conditions on this verified evidence and the confirmed label to construct structured three-way differential reasoning targets. Downstream student VLMs are fine-tuned on Stage-3 records and evaluated on held-out test imagery with zero label exposure.}
\label{fig:pipeline}
\end{figure*}

As illustrated in Fig.~\ref{fig:pipeline}, the pipeline enforces strict structural separation between initial visual perception and subsequent diagnostic reasoning.

\subsubsection{Role of Models and Grammar-Constrained Decoding}
Observation extraction is performed by LLM-1 (Qwen3.6-27B) \cite{qwen36}. To reduce the risk of finding inversion during visual observation, the model operates under a \emph{strictly label-blind} protocol: no disease labels, candidate classes, agricultural metadata, or diagnostic hints are injected into the prompt. To guarantee deterministic syntactic compliance, decoding is bounded via XGrammar \cite{dong2024}, which compiles the schema directly into the inference engine (vLLM) \cite{kwon2023}. This ensures 100\% compliance with a fixed 20-field JSON morphological schema without runtime formatting errors. All diagnostic vocabulary (e.g., ``blight'', \emph{Alternaria}, \emph{Phytophthora}) is strictly suppressed during token decoding.

\subsubsection{Guiding Principles of Visual Perception}
Stage~1 visual extraction is governed by six invariant principles:
\begin{enumerate}
    \item \textbf{Comprehensive visibility}: Extract every morphological feature visibly present across the leaf cuticle, veins, and surrounding canvas.
    \item \textbf{Prohibition of interpretation}: Avoid subjective clinical deductions, disease classifications, or severity conjectures.
    \item \textbf{Pixel-grounded reliance}: Restrict descriptors strictly to direct visual evidence without assuming external agronomic priors.
    \item \textbf{Explicit tri-state observability}: Every field must be annotated with an observability state: \texttt{clear} (clearly visible with sharp contrast), \texttt{uncertain} (partially visible, shadowed, or blurred), or \texttt{not\_visible} (occluded or outside the field of view).
    \item \textbf{Negative evidence preservation}: Adhere to the principle that \emph{absence of evidence is not evidence of absence}; unobservable structures are flagged as \texttt{not\_visible/unclear} rather than presumed absent.
    \item \textbf{No external knowledge injection}: Restrict extraction to observable morphology without extrapolating cultivar traits or microclimatic history.
\end{enumerate}

\subsubsection{Pass 1: Raw Observation Extraction}
Pass~1 processes the ingested leaf image through Qwen3.6-27B under strict grammar-constrained decoding. Rather than permitting unconstrained natural-language descriptions that often introduce subjective bias or premature diagnostic assumptions, Pass~1 extracts a complete 20-field raw observation schema. This schema systematically decouples visual observation from disease reasoning across four structural domains:

\paragraph{Morphological and Spatial Distribution}
This domain details the physical geometry, spatial arrangement, and structural integrity of foliar abnormalities across the lamina without conjecturing pathogen identity:
\begin{itemize}
    \item \textbf{Discoloration presence \& count}: \texttt{leaf\_surface\_discoloration} establishes primary lesion emergence (\textit{yes} or \textit{no}). If present, \texttt{region\_count\_range} categorizes lesion abundance into discrete bins (\textit{1}, \textit{2--5}, \textit{6--20}, or \textit{$>$20}) to separate localized focal infections from widespread systemic outbreaks.
    \item \textbf{Spatial coalescing \& boundary morphology}: \texttt{region\_coalescence} tracks spatial clustering dynamics (\textit{separate}, \textit{partial merging}, or \textit{coalesced sheets}), while \texttt{boundary\_complexity} documents margin curvature (\textit{smooth}, \textit{angular}, \textit{jagged}, or \textit{highly jagged/dendritic}), capturing cellular containment along leaf parenchymal walls.
    \item \textbf{Zonation \& interior structure}: \texttt{concentric\_ring\_count} quantifies circular alternating bands (\textit{0}, \textit{1}, \textit{2--5}, or \textit{$>$5}) characteristic of target-board necroses, while \texttt{region\_fill\_density} assesses interior necrotic compaction (\textit{compact}, \textit{structured}, or \textit{diffuse/merging}).
    \item \textbf{Size distribution \& canopy coverage}: \texttt{discolored\_region\_size\_distribution} characterizes lesion diameter regimes (\textit{tiny pinpricks}, \textit{medium [2--5\,mm]}, or \textit{large blotches}), and \texttt{largest\_discolored\_region\_fraction} quantifies the proportional leaf area consumed by the dominant lesion (\textit{$<$5\%}, \textit{5--15\%}, \textit{10--20\%}, or \textit{$>$30\%}).
    \item \textbf{Topography \& tissue degradation}: \texttt{surface\_geometry} captures three-dimensional deformations of the leaf blade (\textit{flat and paper-thin}, \textit{raised/blistered}, or \textit{cupped}), while \texttt{tissue\_integrity} detects mechanical breakdown of necrotic centers (\textit{intact/no holes} or \textit{shattering/shot-hole necrosis}).
\end{itemize}

\paragraph{Chromatic and Margin Transition Cues}
Color transitions and margin sharpness provide sensitive indicators of active pathogen invasion fronts versus quiescent necroses:
\begin{itemize}
    \item \textbf{Internal color \& reaction zone}: \texttt{internal\_chromatic\_distribution} documents necrotic core pigmentation (e.g., dark brown, tan, purplish black). \texttt{transition\_zone\_color} records peripheral halo reaction colors (\textit{none}, \textit{yellow chlorotic}, or \textit{dark olive green}).
    \item \textbf{Halo width \& distribution}: \texttt{transition\_band\_width} measures margin diffusion (\textit{direct transition}, \textit{2--5\,px}, \textit{3--8\,px}, or \textit{$>$8\,px}), while \texttt{chlorosis\_localization\_pixels} isolates chlorotic patterns (\textit{none}, \textit{narrow halo [3--8\,px]}, or \textit{diffuse across canopy}).
    \item \textbf{Background canvas}: \texttt{background\_canvas\_color} records unaffected laminar coloration (\textit{green foliage}, \textit{vibrant green}, or \textit{senescent yellow}) to calibrate color constancy under variable lighting.
\end{itemize}

\paragraph{Venation and Surface Texture}
Vascular constraints and superficial signs capture pathogen containment and sporulation:
\begin{itemize}
    \item \textbf{Vascular interaction}: \texttt{vein\_color\_change} detects vascular pigmentation alterations (\textit{normal green}, \textit{darkened/brown}, or \textit{chlorotic}), while \texttt{vein\_crossing\_frequency} evaluates whether lesion growth is restricted by leaf venation (\textit{vein-bounded}, \textit{vein-crossing}, or \textit{unclear/obscured}).
    \item \textbf{Superficial signs}: \texttt{surface\_residue\_presence} registers tangible pathogen signs and surface moisture (\textit{none visible}, \textit{white abaxial sporulation}, or \textit{dew droplets}) without premature taxonomic classification.
\end{itemize}

\paragraph{Metadata and Observability}
To prevent the hallucination of unresolvable fine structures, Pass~1 explicitly tracks epistemic observability:
\begin{itemize}
    \item \textbf{Tri-state observability}: Maps each feature individually to \texttt{clear} (sharply resolved), \texttt{uncertain} (partially obscured, blurred, or shadowed), or \texttt{not\_visible} (occluded or out-of-frame).
    \item \textbf{Protocol compliance}: \texttt{captured\_from\_image} serves as a model-generated protocol-compliance flag indicating that the finalized record is intended to contain image-derived evidence only. Actual visual correctness is evaluated separately through the evidence audit.
\end{itemize}

\subsubsection{Pass 1: Self-Check Consistency Gate}
Before candidate observations advance, Pass~1 executes an automated self-check consistency gate. This gate verifies schema compliance, syntactic format, relational logic, and observability alignment, as formalized in Algorithm~\ref{alg:stage1}. If the candidate JSON fails any check, it is automatically rejected, and LLM-1 re-extracts the observation. Upon successful validation, the raw observation data advances to Stage~2.

\begin{algorithm}[t]
\caption{Label-Blind Visual Extraction and Consistency Gate}
\label{alg:stage1}
\begin{algorithmic}[1]
\Require Leaf Image $I$, Max Retries $M=3$, Schema $S$
\State $attempt \gets 0$
\State $valid \gets \text{False}$
\While{$attempt < M$ \textbf{and not} $valid$}
    \State $json\_out \gets \text{LLM}_1\text{.generate}(I, \text{constraint}=S)$
    \State $valid\_syntax \gets \text{CheckSyntax}(json\_out, S)$
    \State $valid\_logic \gets \text{CheckRelationalLogic}(json\_out)$
    \State $valid\_obs \gets \text{CheckObservability}(json\_out)$
    \If{$valid\_syntax$ \textbf{and} $valid\_logic$ \textbf{and} $valid\_obs$}
        \State $valid \gets \text{True}$
    \Else
        \State $attempt \gets attempt + 1$
    \EndIf
\EndWhile
\If{\textbf{not} $valid$}
    \State \Return \text{Error: Extraction Failed}
\Else
    \State \Return $json\_out$ \Comment{Proceeds to Stage 2 Audit}
\EndIf
\end{algorithmic}
\end{algorithm}

\subsection{Stage 2: Evidence Validation (Grounding \& Curation)}
Syntactic compliance does not guarantee empirical visual truth. Stage~2 implements an adversarial cross-model visual audit using LLM-2 (InternVL3-38B-AWQ \cite{zhu2025internvl}). Stage~1 is strictly label-blind. Stage~2 performs visual grounding using Stage-1 evidence; reference metadata may be retained but is explicitly prohibited from being treated as visual evidence.

\subsubsection{Pass 2: Claim-by-Claim Visual Grounding}
Pass~2 audits each candidate claim against localized image patches:
\begin{enumerate}
    \item Localizes the image regions supporting each assertion.
    \item Confirms the physical presence of the claimed morphological feature.
    \item Calibrates numerical bounds (e.g., lesion fractions, pixel widths).
    \item Updates observability: if an assertion cannot be corroborated from pixels, it is updated to \texttt{"not\_visible/unclear"}.
\end{enumerate}

\subsubsection{Pass 2.5: Cross-Check and Contradiction Detection}
Pass~2.5 conducts multi-field relational audits to detect optical conflicts:
\begin{itemize}
    \item Region count vs.\ coalescence degree.
    \item Boundary complexity vs.\ internal fill density.
    \item Transition zone coloration vs.\ transition band width.
    \item Surface geometry vs.\ cuticle reflectivity.
    \item Tissue integrity vs.\ necrotic perforation.
    \item Chromatic distribution vs.\ canvas background.
\end{itemize}
The output is a structured \textbf{Consistency Report} classifying findings into three severity tiers: \texttt{No issues}, \texttt{Minor issues}, or \texttt{Major contradictions}.

\subsubsection{Pass 2.6: Contradiction Resolution}
Pass~2.6 reconciles flagged discrepancies. Descriptors are aligned toward the most strongly supported visual evidence; the grounding prompt explicitly prohibits introduction of unsupported or unseen visual features. If two descriptors conflict, the model resolves them toward pixel facts or downgrades the claim to \texttt{uncertain}.

\subsubsection{Pass 2.7: Merge and Finalize}
Pass~2.7 integrates all verified claims:
\begin{enumerate}
    \item Merges patch corrections and resolved descriptors.
    \item Prunes duplicate or redundant assertions.
    \item Enforces complete schema compliance and logical coherence.
    \item Confirms final observability alignment and asserts \texttt{captured\_from\_image = true}.
\end{enumerate}

\subsubsection{Intermediate Artifact: The Final Validated Dataset}
\begin{figure*}[t]
\centering
\begin{tabularx}{\textwidth}{@{}p{0.24\textwidth}@{\hspace{3.5mm}}p{0.36\textwidth}@{\hspace{3.5mm}}X@{}}
\toprule
\textbf{(a) Input Potato Leaf Image} & \textbf{(b) Instruction Prompt / Questions JSON} & \textbf{(c) Generated Evidence \& Reasoning Answer} \\
\midrule
\vspace{0pt}
\centering
\fbox{\includegraphics[width=0.22\textwidth]{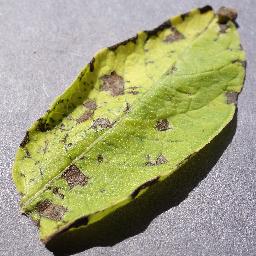}}

\vspace{2mm}
\begin{minipage}[t]{0.23\textwidth}
\raggedright\scriptsize
\textbf{Record ID}: \texttt{0a0744dc...7575}\\
\textbf{Reference Class}: Early Blight\\
\textbf{Key Foliar Findings}:\\
$\bullet$ Severe laminar chlorosis\\
$\bullet$ Irregular jagged necrotic spots\\
$\bullet$ Multi-focal lesion merging\\
$\bullet$ Intact leaf tissue (no holes)
\end{minipage}
&
\vspace{0pt}
\begin{minipage}[t]{\linewidth}
\raggedright\scriptsize
\textbf{System Directive}:\\
\textit{You are an expert plant pathologist specializing in potato crop pathology. Analyze the provided potato leaf image systematically.}

\vspace{2mm}
\textbf{Visual Diagnostic Task (User Query)}:
\begin{itemize}
  \setlength{\itemsep}{1.5pt}
  \setlength{\parskip}{0pt}
  \item \textbf{1. Morphological Claims}: Extract observable visual features across 20 canonical fields with explicit tri-state observability (\texttt{clear}, \texttt{uncertain}, \texttt{not\_visible}).
  \item \textbf{2. Optical Consistency}: Audit spatial, margin, and chromatic assertions for cross-field contradictions.
  \item \textbf{3. Tripartite Differential}: Concurrently evaluate:
  \begin{itemize}
    \setlength{\itemsep}{1pt}
    \item Healthy
    \item Early Blight (\textit{Alternaria solani})
    \item Late Blight (\textit{Phytophthora infestans})
  \end{itemize}
  Assign supporting evidence, conflicting evidence, and diagnostic support score ($0\text{--}100$).
  \item \textbf{4. Confirmed Diagnosis}: Produce primary diagnosis, model-reported diagnostic support score (0--100), and grounded pathological justification.
\end{itemize}
\end{minipage}
&
\vspace{0pt}
\begin{minipage}[t]{\linewidth}
\raggedright\scriptsize
\textbf{Validated Evidence (Stage 2 Output)}:
\begin{itemize}
  \setlength{\itemsep}{1.5pt}
  \setlength{\parskip}{0pt}
  \item \texttt{boundary\_complexity}: \textit{jagged} (\texttt{clear})
  \item \texttt{chlorosis\_localization}: \textit{3--8\,px} (\texttt{uncertain})
  \item \texttt{discolored\_region\_size}: \textit{medium (2--5\,mm)} (\texttt{clear})
  \item \texttt{concentric\_ring\_count}: \textit{2--5} (\texttt{clear})
\end{itemize}

\vspace{2mm}
\textbf{Differential Reasoning (Stage 3 Target)}:
\begin{itemize}
  \setlength{\itemsep}{1.5pt}
  \setlength{\parskip}{0pt}
  \item \textbf{Healthy}: Contradicted by necrotic lesions and chlorosis (support score = 0/100).
  \item \textbf{Late Blight}: Contradicted by 2--5 concentric rings and lack of water-soaking; abaxial sporulation obscured (support score = 10/100).
  \item \textbf{Early Blight}: Supported by 2--5 concentric rings, chlorotic halo, and structured fill (support score = 90/100).
\end{itemize}

\vspace{2mm}
\textbf{Final Diagnosis}: \textbf{Early Blight} (Diagnostic Support Score: 90/100)\\
\textbf{Pathological Justification}: \textit{Robustly supported by 2--5 concentric rings, structured lesion fill, and chlorotic halo. Late blight is contradicted by prominent zonation and absence of water-soaked margins.}
\end{minipage}
\\
\bottomrule
\end{tabularx}
\caption{End-to-end multimodal instruction tuning example for potato leaf sample \texttt{0a0744dc-8486-4fbb-a44b-4d63e6db6197\_\_\_RS\_Early.B 7575}. (a)~Actual input RGB photograph from the dataset exhibiting characteristic early blight necrosis and chlorosis. (b)~Structured visual pathology query specifying the four-part diagnostic reasoning task. (c)~Synthesized multimodal target combining Stage-2 verified morphological evidence with Stage-3 three-way differential reasoning and justified diagnostic prediction.}
\label{fig:leaf_qa_example}
\end{figure*}

The completion of Stage~2 produces the \textbf{Final Validated Dataset}, representing the curated evidence representation for downstream reasoning:
\begin{itemize}
    \item \texttt{record\_id}: Unique persistent specimen identifier.
    \item \texttt{class\_label}: Confirmed laboratory reference diagnosis.
    \item \texttt{claims}: The 20-field validated visual evidence dictionary with associated \texttt{observability} mappings.
\end{itemize}
\textbf{Fundamental Invariant}: Stage~3 reasoning is strictly restricted to these validated claims; no external visual features may be hypothesized or introduced. Listing~\ref{lst:stage2_validated_evidence} illustrates an authentic Stage~2 validated evidence record, and Fig.~\ref{fig:leaf_qa_example} visualizes the complete multimodal instruction-tuning triad for this specimen: the physical leaf photograph, its diagnostic query, and its differential reasoning answer.

\begin{lstlisting}[caption={Validated visual evidence JSON (Stage 2 Output / Stage 3 Input) with 20-field claims and observability attributes.}, label={lst:stage2_validated_evidence}]
{
  "record_id": "0a0744dc...RS_Early.B 7575",
  "class_label": "Early Blight",
  "captured_from_image": true,
  "claims": {
    "leaf_surface_discoloration": "yes",
    "region_count_range": "6-20",
    "region_coalescence": "partial merging",
    "boundary_complexity": "jagged",
    "concentric_ring_count": "2-5",
    "region_fill_density": "structured",
    "discolored_region_size": "medium (2-5mm)",
    "largest_discolored_fraction": "10-20%",
    "internal_chromatic_dist": "dark brown, tan",
    "transition_zone_color": "yellow",
    "transition_band_width": "3-8px",
    "chlorosis_localization": "3-8 px",
    "background_canvas_color": "green foliage",
    "vein_color_change": "green",
    "vein_crossing_frequency": "unclear/obscured",
    "surface_geometry": "flat, paper-thin",
    "surface_reflectivity": "matte (dry)",
    "tissue_integrity": "no holes",
    "surface_residue_presence": "none visible",
    "image_exposure_clarity": "clear"
  },
  "observability": {
    "boundary_complexity": "clear",
    "concentric_ring_count": "clear",
    "chlorosis_localization": "uncertain",
    "surface_residue_presence": "clear",
    "vein_crossing_frequency": "not_visible"
  }
}
\end{lstlisting}

\subsection{Stage 3: Evidence-Bound Reasoning \& Instruction Target Construction}
Stage~3 converts validated visual evidence into structured instruction targets using LLM-3 (Qwen3.6-27B) \cite{qwen36}. Stage~3 operates strictly as a target-conditioned supervised reasoning-record generator, not an independent label predictor or annotation-quality oracle.

\subsubsection{Separation of Concerns and Fixed Operational Rules}
Stage~3 receives the confirmed reference class solely to construct a supervised instruction target. The reasoning process is bound by strict operational rules:
\begin{enumerate}
    \item \textbf{Tripartite epistemological distinction}: Explicitly distinguish between:
    \begin{itemize}
        \item \textit{Direct Observation}: What is visibly present in the image (e.g., concentric rings, yellow halos).
        \item \textit{Pathological Interpretation}: What the visual finding indicates biologically (e.g., diurnal fungal growth cycles).
        \item \textit{Diagnostic Significance}: How the finding weighs across competing diagnostic hypotheses.
    \end{itemize}
    \item \textbf{Observability semantics}: \texttt{clear} does not imply definitive pathology, and \texttt{uncertain} does not imply disease absence.
    \item \textbf{Temporal constraint}: Strict prohibition on inferring disease progression rates, lesion age, inoculation timing, or historical dynamics.
\end{enumerate}

\subsubsection{Three-Way Differential Reasoning Task}
The model must simultaneously evaluate three competing diagnostic hypotheses: (1)~\textbf{Healthy}, (2)~\textbf{Early Blight} (\textit{Alternaria solani}), and (3)~\textbf{Late Blight} (\textit{Phytophthora infestans}). Although our entire dataset, data generation, and fine-tuning experiments exclusively contain confirmed blight-infected leaves (Early Blight and Late Blight), the reasoning schema deliberately incorporates Healthy as a baseline differential hypothesis. This forces the model to verify whether observed lesions contradict leaf health (e.g., assigning a 0/100 support score to Healthy due to necrosis and chlorosis) rather than taking disease presence as an unexamined given. For each hypothesis, it partitions the evidence into:
\begin{itemize}
    \item \textbf{Supporting Evidence}: Observed features characteristic of the disease.
    \item \textbf{Contradictory Evidence}: Observed features conflicting with the disease.
    \item \textbf{Unknown Evidence}: Critical diagnostic features that were unobservable or occluded. In the Stage-3 reasoning dataset, 4,638 out of 4,890 records (94.8\%) explicitly preserve \texttt{unknown\_features} and propagate them into unknown evidence under each differential hypothesis.
\end{itemize}

\subsubsection{Final Diagnosis and Pathological Justification}
The output synthesizes the final diagnosis:
\begin{itemize}
    \item \texttt{primary\_diagnosis}: Matches confirmed reference class.
    \item \texttt{diagnostic\_confidence}: Model-reported diagnostic support score (0--100) reflecting visual evidence strength only.
    \item \texttt{pathological\_justification}: Synthesizes the strongest evidence for the diagnosis, strongest evidence against, and critical unknowns.
\end{itemize}

This explicit preservation of unknown evidence enforces three key scientific principles within the pipeline:
\begin{itemize}
    \item \textbf{Strict Evidence Boundary}: The model is prohibited from guessing occluded features or hallucinating invisible pathology (e.g., underside sporulation).
    \item \textbf{Epistemic Honesty}: Unobserved features are designated with zero diagnostic weight ($\text{UNKNOWN} \neq \text{ABSENT}$).
    \item \textbf{Confidence Calibration}: As shown in the justification, unobserved features directly calibrate the \texttt{diagnostic\_confidence} score downwards (e.g., dropping certainty to 65\%--75\%), preventing overconfident diagnoses on ambiguous field imagery.
\end{itemize}

\textbf{Disagreement Documentation}: If visible evidence contradicts or fails to support the reference class (e.g., atypical lesion morphology or dry field weathering), the model must explicitly document this tension in \texttt{pathological\_justification} rather than inverting visual findings. Listing~\ref{lst:unknown_evidence_record} illustrates a differential reasoning target highlighting the explicit preservation of unknown features.

\begin{lstlisting}[caption={Differential reasoning target illustrating explicit preservation of \texttt{unknown\_features} and their impact on diagnostic confidence (\texttt{lateblt2606}).}, label={lst:unknown_evidence_record}]
{
  "evidence_summary": {
    "strongest_features": [
      "boundary_complexity: somewhat jagged",
      "discolored_region_size_distribution: large broad sheets (>5mm)",
      "region_fill_density: compact"
    ],
    "contradictory_features": [
      "surface_reflectivity: matte"
    ],
    "unknown_features": [
      "concentric_ring_count: none visible (not_visible)",
      "transition_zone_color: unclear (not_visible)",
      "vein_crossing_frequency: unclear (not_visible)"
    ]
  },
  "differential": {
    "healthy_canvas": {
      "supporting_evidence": ["background_canvas_color: vibrant green"],
      "contradictory_evidence": ["leaf_surface_discoloration: yes"],
      "unknown_evidence": [],
      "clinical_interpretation": "Definitively ruled out by necrotic lesions.",
      "confidence": 0
    },
    "early_blight": {
      "supporting_evidence": ["region_fill_density: compact", "surface_reflectivity: matte"],
      "contradictory_evidence": ["discolored_region_size_distribution: >5mm broad sheets"],
      "unknown_evidence": [
        "concentric_ring_count: not_visible prevents checking target-board rings",
        "transition_zone_color: not_visible prevents checking chlorotic halo"
      ],
      "clinical_interpretation": "Plausible due to compact necrosis, but hindered by missing rings.",
      "confidence": 45
    },
    "late_blight": {
      "supporting_evidence": [
        "boundary_complexity: somewhat jagged",
        "discolored_region_size_distribution: >5mm broad sheets"
      ],
      "contradictory_evidence": ["surface_reflectivity: matte (atypical for active sporulation)"],
      "unknown_evidence": [
        "transition_zone_color: not_visible obscures water-soaked margin",
        "vein_crossing_frequency: not_visible removes structural check"
      ],
      "clinical_interpretation": "Strongly supported by expansive necrotic sheets with jagged margins.",
      "confidence": 75
    }
  },
  "final_diagnosis": {
    "primary_diagnosis": "Late Blight",
    "diagnostic_confidence": 75,
    "pathological_justification": "Supported by broad sheet-like necrosis and jagged margins. Diagnostic confidence is capped at 75% because critical confirmatory features (concentric zonation and transition band color) are unobservable."
  }
}
\end{lstlisting}

\subsection{Evidence Audit}

\begin{table}[htbp]
\centering
\small
\caption{Automated risk-targeted evidence audit. The sample is not random and the judge is not human ground truth.}
\label{tab:audit}
\begin{tabularx}{\columnwidth}{>{\raggedright\arraybackslash}Xr}
\toprule
\textbf{Audit quantity} & \textbf{Result} \\
\midrule
Records audited & 150 \\
Evaluable claims & 2,684 \\
Mean grounding score & 90.58 / 100 \\
Mean reasoning score & 87.57 / 100 \\
Diagnostic-alignment score & 88.13 / 100 \\
Overall audit score & 87.58 / 100 \\
Claim-level grounded precision & 87.78\% \\
Unsupported claims & 2.83\% \\
Direct contradictions under audit rubric & 0\% \\
\bottomrule
\end{tabularx}
\end{table}

After corpus generation, 150 quality-risk records were selected for an automated stress audit. Selection prioritized records likely to expose grounding or reasoning failures rather than forming a random sample, so the audit should not be interpreted as an unbiased estimate of corpus-wide error prevalence. An independent Azure-hosted GPT-4.1-mini multimodal judge received the image, the 20 evidence fields, Stage-3 reasoning, and the class label with an explicit instruction that the class label was metadata rather than visual evidence.

The audit covered 2,684 evaluable claims across the 150 records. It reported a mean grounding score of 90.58/100, mean reasoning score of 87.57/100, diagnostic-alignment score of 88.13/100, and overall score of 87.58/100. At claim level, the audit reported 87.78\% grounded precision, 2.83\% unsupported claims, and 0\% direct contradictions under its rubric (Table~\ref{tab:audit}).
These automated metrics provide reproducible quality-control signals, but they remain subject to model biases and cannot replace blinded human expert pathology review.

\section{Fine-Tuning and Evaluation}

\subsection{Supervision Ablation Protocol}
\label{sec:ablation_method}
We used two complementary designs. The cross-model comparison pairs Diagnosis Only and Stage 1 Structured within Gemma 4 26-a4b, Mistral Small 3.1 24B, and Qwen3.8-27B. The Gemma supervision ablation adds three targets to that pair, for nine distinct runs in total. All runs used the original saved split of 3,723 training, 465 validation, and 466 test images. The test set comprised 247 Early Blight and 219 Late Blight images. These experiments address binary discrimination between the two diseases.

All ablation runs used BF16 LoRA ($r=16$, $\alpha=16$, dropout 0), effective batch size 16, AdamW 8-bit, 35 warm-up steps, three scheduled epochs, and seed 3407. The adapter with the lowest validation loss was selected for evaluation. Gemma used a sequence limit of 2,048, learning rate $2\times10^{-4}$, and batch size 1 with 16 accumulation steps. Qwen and Mistral used a sequence limit of 4,096, learning rate $2\times10^{-5}$, and batch size 2 with eight accumulation steps. Each model pair used the same base revision and training settings. Training used a shared image-first instruction and response-only supervision (Appendix~\ref{app:ablation_prompt}). Each training target contained the reference diagnosis. The target variants were:
\begin{enumerate}
    \item \textbf{Diagnosis Only}: the reference diagnosis in JSON.
    \item \textbf{Freeform Caption}: an image description followed by the reference diagnosis. Qwen3.6-27B generated the free-form descriptions from training and validation images without access to class labels or structured observations.
    \item \textbf{Stage 1 Structured}: the label-blind Stage-1 observation fields followed by the reference diagnosis.
    \item \textbf{Stage 2 Grounded}: the final grounded Stage-2 observations followed by the reference diagnosis.
    \item \textbf{Stage 3 Full}: the complete Stage-3 differential-reasoning target, including the final diagnosis.
\end{enumerate}

All nine adapters received the same held-out image and short diagnosis prompt, which requested exactly one of Early Blight and Late Blight in \texttt{final\_diagnosis.primary\_diagnosis}, with no explanation (Appendix~\ref{app:ablation_prompt}). We used greedy decoding with thinking disabled and a limit of 4,196 generated tokens. The Gemma evaluations used an 8,192-token inference context. The cross-model notebooks supported 32,768 tokens of execution context to accommodate longer image inputs. Qwen Diagnosis Only resumed at the larger context after 56 predictions, retaining its original output allowance and scoring rules. Strict scoring parsed the complete response as JSON and required an exact class match. A second rule removed one enclosing Markdown JSON fence, when present, before applying the same parser. Invalid responses counted as errors under both rules. Accuracy used all 466 images, and macro F1 was the unweighted mean of the two class F1 scores.

\subsection{Stage 3 Reasoning Benchmark Protocol}
We also evaluated Stage 3 across Gemma, Qwen, Mistral, and Llama. We hypothesized that training targets that explicitly connect visible evidence to competing diagnoses could support accurate classification when the models were asked to reason. This benchmark tests that setup across four models. It uses the same held-out image set as the supervision ablations, with the original reasoning prompt and scoring procedure.

\subsubsection{Evaluated Multimodal Architectures and Architectural Differences}
To investigate how differing vision-language design paradigms perform on fine-grained plant pathology, we evaluate four open-weights multimodal architectures: Qwen3.8-27B \cite{qwen38}, Gemma 4 26-a4b \cite{gemma4}, Mistral Small 3.1 24B \cite{mistralsmall}, and Llama 3.2 Vision 90B \cite{llama32vision}. These models embody distinct architectural philosophies across multimodal token integration, parameter activation sparsity, and scale:

\begin{enumerate}
    \item \textbf{Qwen3.8-27B}: A natively multimodal vision-language model combining a dynamic-resolution Vision Transformer (ViT) front-end with a 27B dense decoder. Visual features are dynamically patch-merged according to aspect ratio and concatenated directly into the primary token sequence. Its language backbone interleaves Gated DeltaNet and gated attention blocks.
    \item \textbf{Gemma 4 26-a4b}: Google's efficient multimodal model featuring an active-parameter mixture-of-experts/sparse routing design (26B total parameters with $\sim$4B active parameters activated per token, 26-a4b) coupled with a SigLIP-derived multimodal vision encoder. Sparse routing limits the number of expert parameters activated per token.
    \item \textbf{Mistral Small 3.1 24B (Instruct-2503)}: A 24B dense foundation model integrating high-resolution visual processing with Mistral's autoregressive decoder. It incorporates Grouped-Query Attention (GQA) and extended context window attention, providing high throughput on multi-modal instruction-following tasks.
    \item \textbf{Llama 3.2 Vision 90B (Instruct)}: Meta's 90B flagship multimodal architecture. Rather than projecting visual tokens directly into a unified self-attention stream, Llama 3.2 Vision integrates a pre-trained Vision Transformer with a 70B/90B language backbone via dedicated cross-attention adapter layers interspersed throughout the transformer stack. This decouples the core text-generation capabilities while conditioning intermediate language representations on visual features.
\end{enumerate}

These architectural variations yield three key contrasts: (i)~\emph{Multimodal fusion topology}: Qwen, Gemma, and Mistral employ early/unified projection where visual tokens share all transformer attention layers with language, whereas Llama 3.2 Vision utilizes cross-attention gating; (ii)~\emph{Activation sparsity}: Gemma 4 26-a4b activates only $\sim$4B parameters per token, whereas the other three models execute fully dense forward passes; and (iii)~\emph{Model scale}: parameter footprints range from 24B (Mistral) and 26B/27B (Gemma, Qwen) to 90B (Llama).

\subsubsection{Fine-Tuning Configuration and Adaptation Strategy}
For the cross-architecture benchmark, all models were fine-tuned on the saved training split (3,723 records), with 465 validation records and 466 test images. We used Stage-3 targets and ran Unsloth on an NVIDIA GH200 environment equipped with approximately 120\,GB HBM. For Qwen3.8-27B, Gemma 4 26-a4b, and Mistral Small 3.1 24B, the saved notebooks record full 16-bit BF16 low-rank adaptation (LoRA \cite{hu2022}) with rank $r=16$, $\alpha=16$, and dropout 0. For Llama 3.2 Vision 90B, the saved notebook records model loading in 4-bit NormalFloat (BnB QLoRA \cite{dettmers2023}) to accommodate the substantial VRAM demands of multimodal gradient backpropagation. 

Adaptation targeted both vision and language pathways: self-attention projection matrices ($q$, $k$, $v$, $o$) and MLP modules (gate, up, down projections), as well as multimodal cross-attention adapters in Llama 3.2 Vision. Training hyperparameters were tailored per architecture: Qwen3.8-27B and Mistral Small 3.1 utilized sequence length 4096, per-device batch size 2, gradient accumulation 8 (effective batch size 16), and learning rate $2\times10^{-5}$. Gemma 4 26-a4b utilized sequence length 2048, per-device batch size 1, gradient accumulation 16 (effective batch size 16), and learning rate $2\times10^{-4}$. Llama 3.2 Vision 90B used sequence length 2048, per-device batch size 1, gradient accumulation 16 (effective batch size 16), and learning rate $2\times10^{-5}$. All models were trained for 3 epochs on the 3,723 training samples with linear warm-up (5\%), AdamW 8-bit optimization, Unsloth gradient checkpointing, and random seed 3407.

\begin{table}[!t]
\centering
\small
\caption{Multimodal model fine-tuning configurations.}
\label{tab:trainconfig}
\setlength{\tabcolsep}{2.5pt}
\renewcommand{\arraystretch}{1.15}
\begin{tabularx}{\columnwidth}{>{\raggedright\arraybackslash}Xcccc}
\toprule
\textbf{Model} & \textbf{Precision} & \textbf{Seq.} & \textbf{LR} & \textbf{Batch (P$\times$A)} \\
\midrule
Qwen3.8-27B & BF16 LoRA & 4096 & $2\times10^{-5}$ & $2 \times 8 = 16$ \\
Gemma 4 26-a4b & BF16 LoRA & 2048 & $2\times10^{-4}$ & $1 \times 16 = 16$ \\
Mistral Small 3.1 24B & BF16 LoRA & 4096 & $2\times10^{-5}$ & $2 \times 8 = 16$ \\
Llama 3.2 Vision 90B & 4-bit QLoRA & 2048 & $2\times10^{-5}$ & $1 \times 16 = 16$ \\
\bottomrule
\multicolumn{5}{@{}p{\columnwidth}@{}}{\footnotesize All runs: 3,723 training samples, 3 epochs, AdamW 8-bit, LoRA $r=16$, $\alpha=16$, dropout 0, on NVIDIA GH200 (120\,GB). Vision and language projection layers adapted.}
\end{tabularx}
\end{table}

\subsubsection{Held-Out Classification Protocol and Metric Definitions}
The cross-architecture benchmark uses the reasoning prompt on 466 held-out images, comprising 247 Early Blight and 219 Late Blight specimens. Its scoring rules are described below. Section~\ref{sec:ablation_method} defines the protocol for the supervision ablation.
\begin{itemize}
    \item \textbf{Strict Binary Accuracy}: The primary metric, evaluated across all $N=466$ test samples (denominator = 466). A prediction is scored as correct (1) if and only if the primary parsed disease class exactly matches the single ground-truth reference label (\textit{Early Blight} or \textit{Late Blight}). Malformed, unparseable, or indeterminate outputs count as incorrect (0). All four fine-tuned models achieved 100\% generation completion (466/466 parseable structured outputs). Per-class metrics represent class-specific recall under this rule. Macro F1 is computed as the unweighted arithmetic mean of Early Blight and Late Blight F1 scores.
    \item \textbf{Multi-Label / Adjusted Accuracy}: Evaluated over all $N=466$ test images (denominator = 466). In field imagery, co-occurring necrosis or advanced lesion coalescence can produce intermediate foliar phenotypes. Within the benchmark, 28 specimens (13 reference Early Blight, 15 reference Late Blight) exhibit transitional or overlapping blight features. For the 438 non-intermediate cases, strict single-label matching is enforced; for the 28 intermediate cases, a prediction is scored as correct if the model identifies either Early Blight or Late Blight (or ranks both in differential reasoning).
    \item \textbf{Selective Determinate Accuracy}: Evaluated strictly over the subset of specimens exhibiting unambiguous, determinate morphology (denominator = 438, representing 93.99\% benchmark coverage). The 28 intermediate/transitional specimens are filtered from the denominator. This metric measures diagnostic accuracy when ambiguous boundary phenotypes are withheld from evaluation.
\end{itemize}

Neither the 3,723 training samples nor the 466 test images include healthy leaves; all experiments, data generation, fine-tuning, and downstream benchmarking exclusively used confirmed Early Blight and Late Blight specimens. Consequently, the results should not be interpreted as three-class diagnostic screening. Likewise, the 466-image benchmark is distinct from the earlier 203-image Swedish OOD development probe; the present experiment establishes held-out binary performance, not prospective field generalization.

\section{Results}\label{sec:results}

\subsection{Automated Evidence Quality}
Table~\ref{tab:audit} summarizes the risk-targeted audit. The 2.83\% unsupported-claim rate under the automated judge is evidence that unsupported observations remain possible despite constrained extraction and multi-pass grounding. This is important: the pipeline is intended to \emph{reduce and expose} unsupported evidence, not to guarantee its absence. The zero direct contradictions observed under the audit rubric should similarly be interpreted within the limitations of a model-based judge and targeted sample.

\subsection{Five-Condition Gemma Ablation}
\label{sec:ablation_results}
Table~\ref{tab:supervision_ablation} compares the five adapters under the shared diagnosis prompt. No response reached the 4,196-token limit. With one enclosing JSON fence removed, Diagnosis Only led at 97.85\% (456/466), six correct predictions ahead of Freeform Caption and eight ahead of Stage 1 Structured. Freeform Caption and Stage 1 Structured differed by two correct predictions (0.43 percentage points). Stage 2 Grounded and Stage 3 Full scored 94.85\% and 88.20\%, respectively.

\begin{table*}[!t]
\centering
\small
\caption{Gemma 4 26-a4b supervision ablation on 466 held-out images under the shared diagnosis prompt. Fence removal strips a single enclosing Markdown JSON fence before parsing. Invalid responses remain in the denominator.}
\label{tab:supervision_ablation}
\begin{tabular}{@{}lrrrrrr@{}}
\toprule
 & \multicolumn{3}{c}{Strict JSON} & \multicolumn{3}{c}{After fence removal} \\
\cmidrule(lr){2-4}\cmidrule(l){5-7}
\textbf{Training target} & \textbf{Accuracy} & \textbf{Macro F1} & \textbf{Invalid} & \textbf{Accuracy} & \textbf{Macro F1} & \textbf{Invalid} \\
\midrule
Diagnosis Only     & 92.70\% & 95.23\% & 24  & \textbf{97.85\%} & \textbf{97.84\%} & 0 \\
Freeform Caption   & 84.33\% & 89.86\% & 58  & 96.57\% & 96.55\% & 0 \\
Stage 1 Structured & \textbf{96.14\%} & \textbf{96.24\%} & 1 & 96.14\% & 96.24\% & 1 \\
Stage 2 Grounded   & 33.48\% & 49.08\% & 297 & 94.85\% & 94.82\% & 0 \\
Stage 3 Full       & 21.24\% & 33.08\% & 339 & 88.20\% & 89.01\% & 9 \\
\bottomrule
\end{tabular}
\end{table*}

\begin{figure*}[!t]
\centering
\begin{tikzpicture}[x=1.11cm,y=0.037cm,font=\footnotesize]
\foreach \v in {0,20,40,60,80,100}{
  \draw[gray!25] (0,\v) -- (12,\v);
  \node[anchor=east] at (-0.09,\v) {\v};
}
\draw (0,100) -- (0,0) -- (12,0);
\node[rotate=90] at (-0.78,50) {Score (\%)};
\foreach \x/\metric/\diag/\captionval/\stageone/\stagetwo/\stagethree in {
  1.5/Accuracy/97.85/96.57/96.14/94.85/88.20,
  4.5/Early Blight recall/98.79/96.76/94.74/97.17/92.71,
  7.5/Late Blight recall/96.80/96.35/97.72/92.24/83.11,
  10.5/Macro F1/97.84/96.55/96.24/94.82/89.01}{
  \foreach \d/\value/\shade in {
    -0.96/\diag/blue!68!black,-0.48/\captionval/teal!78!black,
    0/\stageone/orange!75!black,0.48/\stagetwo/violet!70!black,
    0.96/\stagethree/red!65!black}{
    \fill[\shade] ({\x+\d-0.20},0) rectangle ({\x+\d+0.20},\value);
    \node[font=\tiny,anchor=south,inner sep=1pt] at ({\x+\d},\value)
      {\pgfmathprintnumber[fixed,precision=1,zerofill]{\value}};
  }
  \node[anchor=north] at (\x,-2) {\metric};
}
\foreach \x/\shade/\name in {
  0.0/blue!68!black/Diagnosis Only,2.32/teal!78!black/Freeform Caption,
  4.85/orange!75!black/Stage 1 Structured,7.50/violet!70!black/Stage 2 Grounded,
  10.08/red!65!black/Stage 3 Full}{
  \fill[\shade] (\x,117) rectangle ++(0.23,5);
  \node[anchor=west] at ({\x+0.28},119.5) {\name};
}
\end{tikzpicture}
\caption{Gemma supervision comparison after removing one enclosing JSON fence. Accuracy and macro F1 use the full 466-image test set. Class recall uses 247 Early Blight and 219 Late Blight images, respectively. Bar labels are rounded to one decimal place.}
\label{fig:ablation_fence_removed}
\end{figure*}
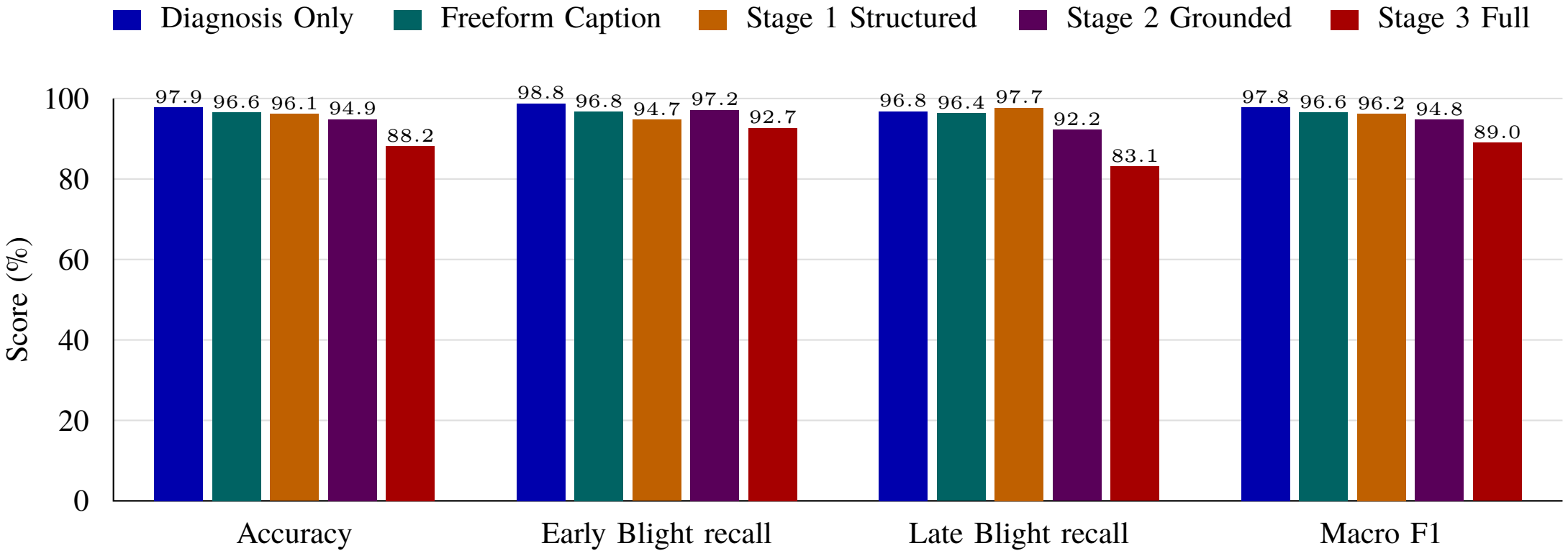

Figure~\ref{fig:ablation_fence_removed} breaks down the fence-removed scores by class. Diagnosis Only achieved the highest Early Blight recall (98.79\%), while Stage 1 Structured achieved the highest Late Blight recall (97.72\%).

Stage 1 Structured had the highest strict JSON accuracy at 96.14\%, with only one invalid response. Fence removal made all 58 previously invalid Freeform Caption responses parseable, including 57 correct diagnoses. It also recovered 297 responses for Stage 2 Grounded and 330 for Stage 3 Full. Of the nine Stage 3 responses still invalid, eight copied the prompt placeholder and one contained malformed JSON. Among its parseable errors, 36 Late Blight images were assigned Early Blight and 10 Early Blight images were assigned Late Blight. Its recall after fence removal was 92.71\% for Early Blight and 83.11\% for Late Blight.

\subsection{Matched Supervision Comparison Across Three Models}
\label{sec:matched_results}

Table~\ref{tab:matched_supervision} reports the six matched runs. After fence removal, Diagnosis Only led within each model. The decline with Stage 1 was 1.72 percentage points for Gemma, 10.09 for Mistral, and 18.45 for Qwen, calculated from the exact counts. Under strict parsing, Mistral Diagnosis Only led across the six runs, and Gemma's Stage 1 condition surpassed its Diagnosis Only condition.

\begin{table*}[!t]
\centering
\small
\caption{Matched supervision comparison on the same 466 test images. Macro F1 and class recalls use fence-removed scoring. Invalid counts are shown before and after fence removal.}
\label{tab:matched_supervision}
\begin{tabular}{@{}llrrrrrr@{}}
\toprule
Model & Target & Strict acc. & Fence-removed acc. & Macro F1 & Early recall & Late recall & Invalid \\
\midrule
Gemma 4 26-a4b & Diagnosis Only & 92.70\% & 97.85\% & 0.9784 & 98.79\% & 96.80\% & 24/0 \\
               & Stage 1 Structured & 96.14\% & 96.14\% & 0.9624 & 94.74\% & 97.72\% & 1/1 \\
Mistral Small 3.1 24B & Diagnosis Only & 96.57\% & 96.57\% & 0.9655 & 96.76\% & 96.35\% & 0/0 \\
                    & Stage 1 Structured & 86.48\% & 86.48\% & 0.8630 & 92.31\% & 79.91\% & 0/0 \\
Qwen3.8-27B & Diagnosis Only & 74.46\% & 74.46\% & 0.7173 & 99.60\% & 46.12\% & 0/0 \\
            & Stage 1 Structured & 56.01\% & 56.01\% & 0.4168 & 99.60\% & 6.85\% & 0/0 \\
\bottomrule
\end{tabular}
\end{table*}

Reparsing all four Mistral and Qwen prediction logs reproduced their scores. The logs matched by image ID and reference label, and every response parsed under the strict rule. In the paired Mistral comparison, 50 images were correct only with Diagnosis Only and three only with Stage 1. The net loss of 47 correct predictions comprised 36 Late Blight and 11 Early Blight cases. In Qwen, all 86 changed predictions were previously correct Late Blight images that Stage 1 assigned Early Blight. Qwen recovered none of its Diagnosis Only errors. Its Stage 1 accuracy was 3.00 points above the 53.00\% accuracy of always choosing Early Blight.

\subsection{Stage 3 Reasoning Benchmark Across Four Models}
\label{sec:stage3_benchmark}
\begin{figure}[!t]
\centering
\includegraphics[width=\columnwidth]{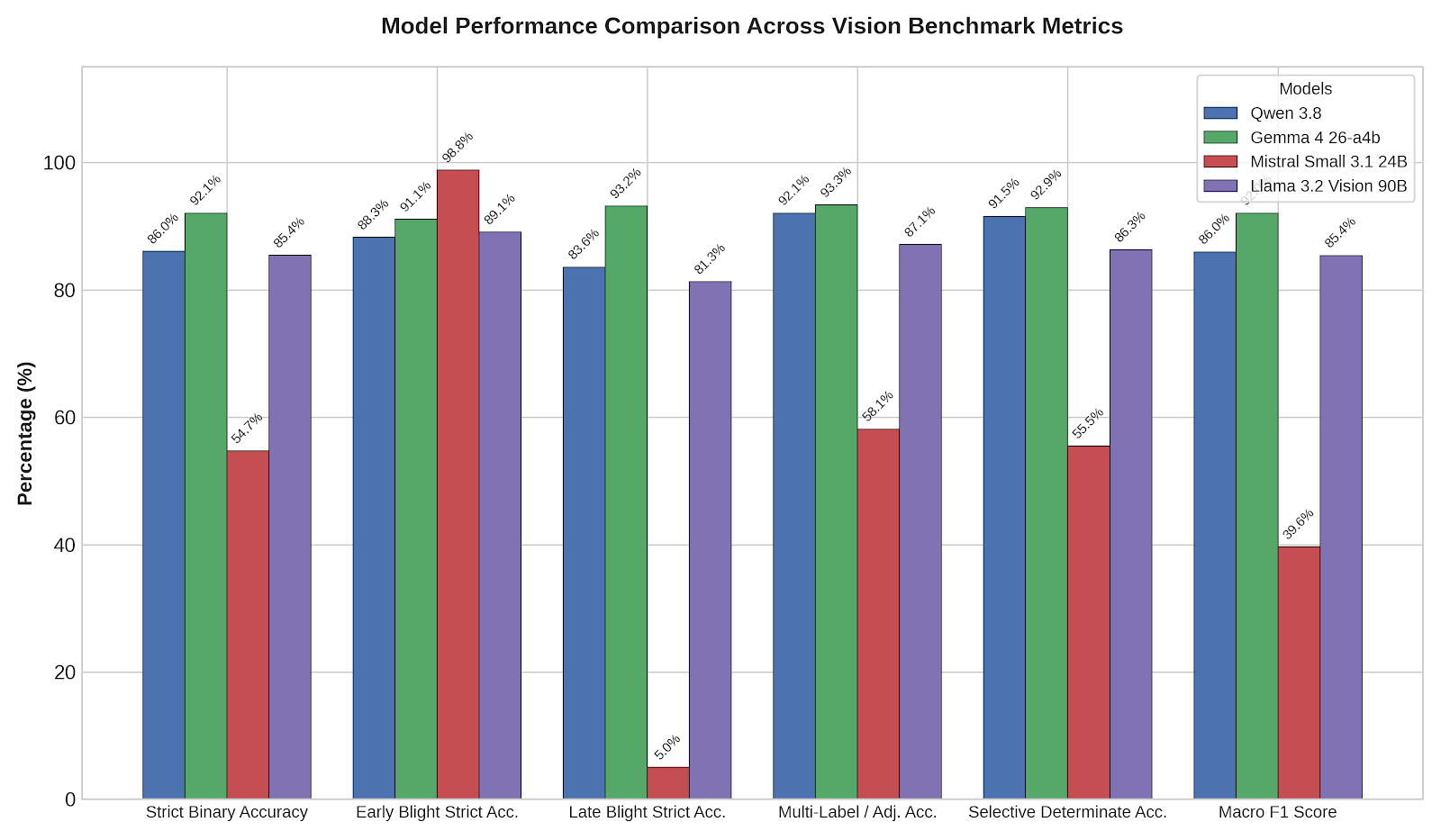}
\caption{Model performance comparison across vision benchmark metrics on the 466-image held-out test set.}
\label{fig:model_comparison}
\end{figure}

Table~\ref{tab:heldout} and Figure~\ref{fig:model_comparison} report the full comparative benchmark on the 466 held-out test images across all four multimodal architectures. All models were evaluated under identical strict parsing constraints, achieving 100\% generation completion rates (466/466 valid JSON/diagnostic outputs with zero token exhaustion).

\begin{table}[!t]
\centering
\footnotesize
\caption{Held-out benchmark results on the 466-image test set across evaluated vision-language models.}
\label{tab:heldout}
\setlength{\tabcolsep}{2.0pt}
\renewcommand{\arraystretch}{1.15}
\begin{tabularx}{\columnwidth}{>{\raggedright\arraybackslash}Xcccccc}
\toprule
\textbf{Model} & \textbf{Strict} & \textbf{Early} & \textbf{Late} & \textbf{Adj.} & \textbf{Det.} & \textbf{F1} \\
\midrule
Qwen 3.8 & 86.0\% & 88.3\% & 83.6\% & 92.1\% & 91.5\% & 86.0\% \\
\textbf{Gemma 4 26-a4b} & \textbf{92.1\%} & 91.1\% & \textbf{93.2\%} & \textbf{93.3\%} & \textbf{92.9\%} & \textbf{92.0\%} \\
Mistral Small 3.1 24B & 54.7\% & \textbf{98.8\%}$^{\dagger}$ & \phantom{0}5.0\% & 58.1\% & 55.5\% & 39.6\% \\
Llama 3.2 Vision 90B & 85.4\% & 89.1\% & 81.3\% & 87.1\% & 86.3\% & 85.4\% \\
\bottomrule
\multicolumn{7}{@{}p{\columnwidth}@{}}{\footnotesize Strict: Binary accuracy; Early/Late: Class recall; Adj.: Multi-label adjusted; Det.: Selective determinate; F1: Macro F1. All models completed 466/466 samples (100\%). $^{\dagger}$Artifact of 97.00\% Early Blight prediction bias.}
\end{tabularx}
\end{table}

\textbf{Diagnostic Performance of Gemma 4 26-a4b:}
Gemma 4 26-a4b achieved the strongest overall performance with balanced class recall: 91.09\% recall and 93.75\% precision on Early Blight, and 93.15\% recall and 90.27\% precision on Late Blight, yielding 92.06\% strict accuracy (429/466) and a 92.04\% Macro F1 score. The model achieves a substantial +9.59\% gain in Late Blight recall over Qwen 3.8 (93.15\% vs.\ 83.56\%) and +11.87\% over Llama 3.2 Vision 90B (93.15\% vs.\ 81.28\%).

\textbf{Performance of Qwen 3.8 and Llama 3.2 Vision 90B:}
Qwen3.8-27B achieved performance close to Llama 3.2 Vision 90B despite its smaller parameter footprint: 86.05\% vs.\ 85.41\% strict accuracy and 85.95\% vs.\ 85.39\% Macro F1. Qwen3.8 also recorded higher multi-label adjusted accuracy (+4.94\%) and selective determinate accuracy (+5.25\%). Architectural differences between these models may contribute to these results, but their causal effects were not isolated in the current experiments.

\textbf{Class-Prediction Skew in Mistral Small 3.1 24B:}
While Mistral Small 3.1 24B produced valid JSON for all test samples (100\% completion rate), it exhibited pronounced class-prediction skew toward Early Blight, classifying 452 out of 466 images (97.00\%) as Early Blight. Consequently, while its Early Blight recall was nominally 98.79\% (244/247), its Late Blight recall was only 5.02\% (11/219), yielding 54.72\% strict binary accuracy and 39.63\% Macro F1. This result is scientifically informative: it demonstrates why per-class recall and Macro F1 are necessary to detect severe class skew that can remain hidden under syntax compliance or single-class recall.

\subsubsection{Error Analysis and Unanimous Failure Cases}
To better understand the limitations of the multimodal architectures, we conducted a qualitative error analysis focusing on the subset of images misclassified by \emph{all four} evaluated models. Across the 466-image held-out test set, exactly four images deceived the entire model ensemble (predicting the opposite class unanimously). Two of these exhibit ambiguous dual symptoms (classified as Intermediate under our clinical criteria), while the other two are core determinate images.

% Show the original photo panel when all four source images are available.
\newif\ifshowerrorphotos
\showerrorphotostrue
\IfFileExists{lateblt2451.jpg}{}{\showerrorphotosfalse}
\IfFileExists{earlyblt12220.jpg}{}{\showerrorphotosfalse}
\IfFileExists{lateblt13308.jpg}{}{\showerrorphotosfalse}
\IfFileExists{e986907b-6948-4c72-93d3-29cb795cc9a1___RS_LB_3837.JPG}{}{\showerrorphotosfalse}
\ifshowerrorphotos
Figure~\ref{fig:error_cases} shows the four cases.
\begin{figure}[htbp]
\centering
\setlength{\tabcolsep}{2pt}
\begin{tabular}{@{} >{\centering\arraybackslash}p{0.48\columnwidth} >{\centering\arraybackslash}p{0.48\columnwidth} @{}}
\includegraphics[width=\linewidth]{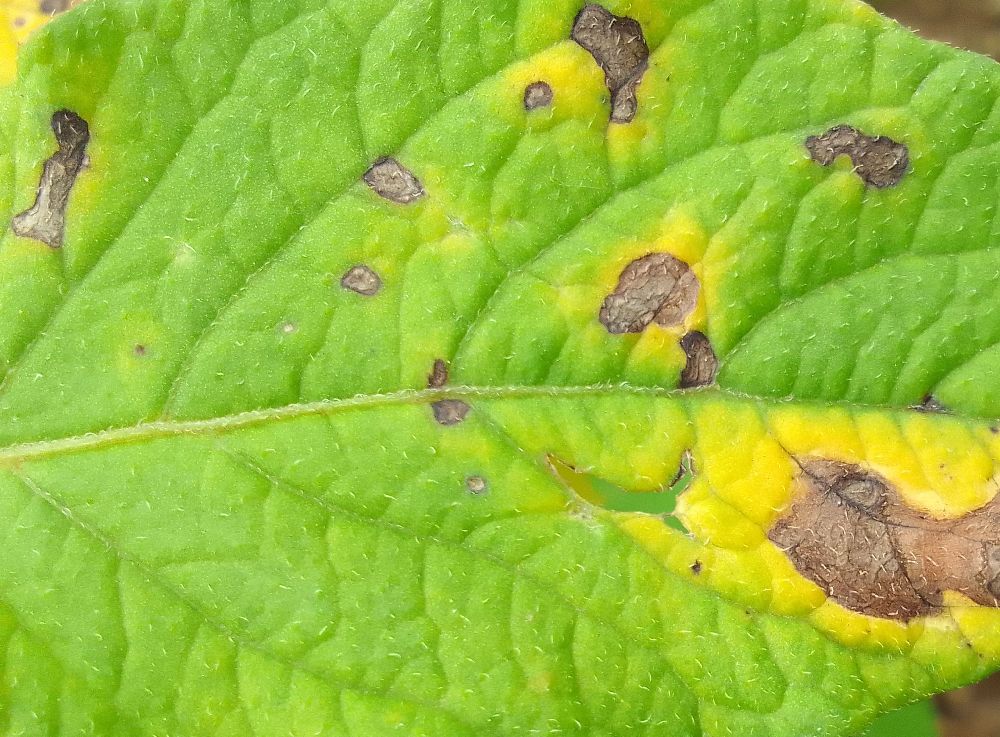} & 
\includegraphics[width=\linewidth]{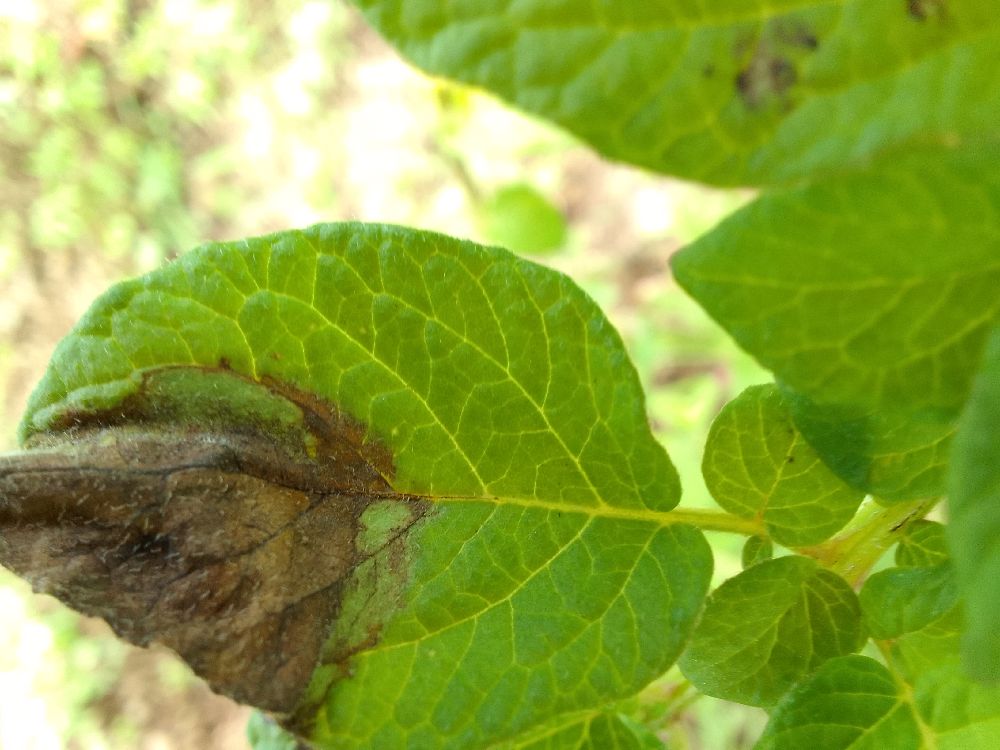} \\
\scriptsize (a) \texttt{lateblt2451}\newline(GT: Late Blight) & 
\scriptsize (b) \texttt{earlyblt12220}\newline(GT: Early Blight) \\[6pt]
\includegraphics[width=\linewidth]{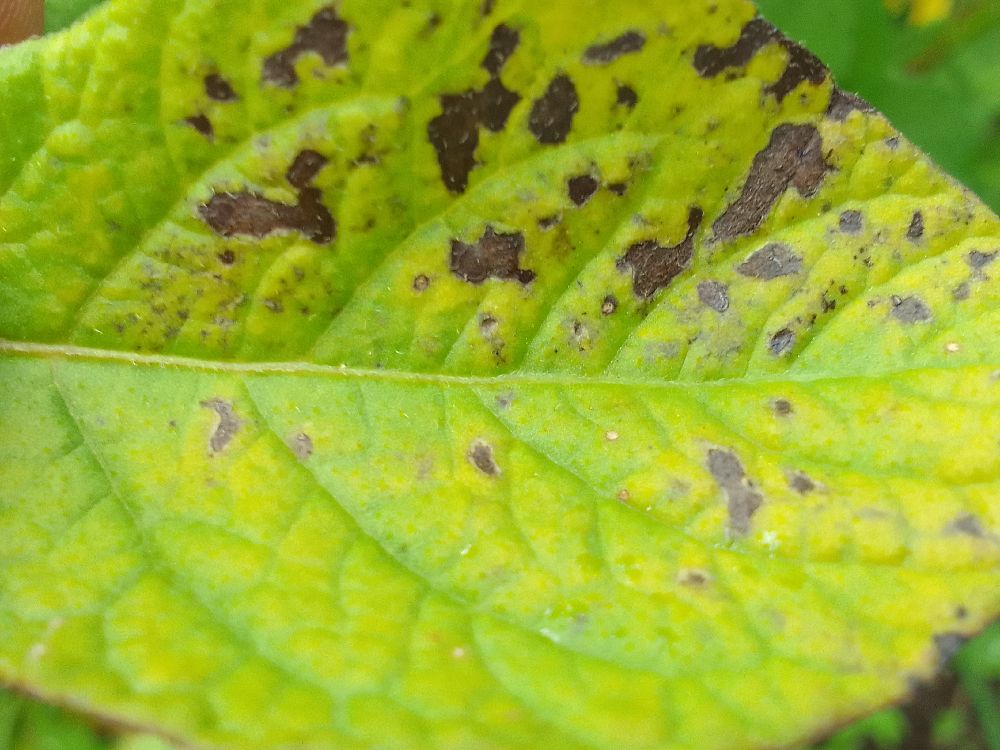} & 
\includegraphics[width=\linewidth]{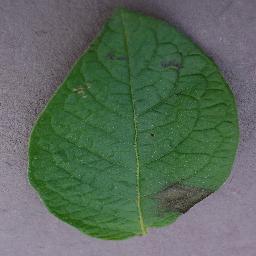} \\
\scriptsize (c) \texttt{lateblt13308}\newline(GT: Late Blight$^\dagger$) & 
\scriptsize (d) \texttt{e986907b...}\newline(GT: Late Blight$^\dagger$)
\end{tabular}
\caption{Four unanimous failure cases across all evaluated models. (a) and (b) represent determinate failures where atypical morphology completely deceived the pipeline. (c) and (d) represent intermediate/dual morphology cases ($^\dagger$) where early-stage or ambiguous symptoms overlap between classes.}
\label{fig:error_cases}
\end{figure}
\else
Table~\ref{tab:error_cases} lists the four cases.

\begin{table}[!t]
\centering
\footnotesize
\caption{Images misclassified by all four architectures in the reasoning benchmark.}
\label{tab:error_cases}
\begin{tabularx}{\columnwidth}{@{}Xlll@{}}
\toprule
\textbf{Record ID} & \textbf{Reference} & \textbf{Prediction} & \textbf{Cohort} \\
\midrule
\texttt{lateblt2451} & Late & Early & Determinate \\
\texttt{earlyblt12220} & Early & Late & Determinate \\
\texttt{lateblt13308} & Late & Early & Intermediate \\
\texttt{e986907b...3837} & Late & Early & Intermediate \\
\bottomrule
\end{tabularx}
\end{table}
\fi

\textbf{1. Determinate Failures:}
\begin{itemize}
    \item \textbf{Atypical Late Blight mimicking Early Blight (\texttt{lateblt2451.jpg}):} The ground truth is Late Blight, but all models confidently predicted Early Blight. The lesion exhibits discrete, medium-sized, completely separated necrotic patches with matte surface absorption and distinct non-diffuse edges rather than expansive, water-soaked, coalescing sheets. The models uniformly interpreted these isolated, well-demarcated necrotic spots as typical \textit{Alternaria solani} lesions.
    \item \textbf{Atypical Early Blight mimicking Late Blight (\texttt{earlyblt12220.jpg}):} The ground truth is Early Blight, yet all models predicted Late Blight. The sample shows a massive, continuous, highly irregular/dendritic necrotic region ($>$5\,mm broad sheet) with zero observable concentric rings. Because the classic target-board zonation was completely absent and the lesion was large and jagged, every model favored \textit{Phytophthora infestans}.
\end{itemize}

\textbf{2. Intermediate / Dual Morphology Failures:}
\begin{itemize}
    \item \textbf{Scattered Focal Spots (\texttt{lateblt13308.jpg}):} Ground truth is Late Blight (Intermediate). The leaf presents more than 20 small, completely separate focal points across the lamina with generalized pale chlorosis. Because the lesions did not coalesce into broad blights and remained small and isolated, all four architectures leaned toward Early Blight spotting.
    \item \textbf{Early stage mimicry (\texttt{RS\_LB\_3837.JPG}):} Ground truth is Late Blight (Intermediate). The image features small, circular/smooth isolated necrotic spots occupying less than 5\% of the leaf area with sharp margins and no active water-soaking or sporulation halos. Macroscopically, these mimic early-stage \textit{Alternaria} lesions, prompting all four models to diagnose Early Blight.
\end{itemize}

\textbf{3. Post-Detachment Desiccation in Benchmarks:}
In some photographs of detached leaves, we observed dry lesions without clear water-soaked margins. Such margins can help distinguish late blight \cite{uconnblight}. The images alone cannot establish when the leaves dried or whether drying caused the prediction errors.

\paragraph{Comparison with the reasoning benchmark.}
The original Stage-3 Gemma run scored 92.06\% (429/466) with the reasoning prompt and the benchmark's scoring procedure (Table~\ref{tab:heldout}). The Stage 3 Full ablation scored 88.20\% (411/466) after fence removal with the short diagnosis prompt. This is an observed difference of 18 correct predictions (3.86 percentage points) between the two evaluation setups. The comparison describes performance under the two prompts and their respective scoring rules. It does not isolate a causal effect of prompt wording.

\subsection{Development Findings That Motivated the Pipeline}
Earlier CropCare experiments included direct image-label LoRA tuning and free-form caption generation. The small direct-supervision runs showed poor held-out generalization consistent with overfitting, while free-form captions often omitted diagnostically useful visual attributes such as lesion zonation, vein interaction, and tissue state. These experiments motivated the shift toward a fixed evidence schema. They are treated as development observations rather than causal proof that image-label supervision is inherently inadequate or that any particular model ``memorized pixels.''

The preliminary 203-image Swedish probe also demonstrated that high in-distribution performance could coexist with severe OOD degradation. Since that probe influenced development, its 16.75\% result is evidence of a project-specific domain-shift failure, not an unbiased final estimate of model performance in Swedish agriculture.

\section{Discussion}

\subsection{Diagnostic Accuracy, Supervision, and Output Compliance}
Diagnosis Only showed that models can learn the binary task from the available image--diagnosis pairs. Gemma and Mistral reached 97.85\% and 96.57\% accuracy after fence removal, while Qwen reached 74.46\%. No training-size sweep was conducted, so these scores describe performance at the observed dataset size.

Under the shared diagnosis prompt, generated Stage 1 observations lowered fence-removed accuracy in all three models. The effect was model dependent in magnitude. Mistral and Qwen lost substantial Late Blight recall, whereas Gemma's Late Blight recall increased from 96.80\% to 97.72\% while its Early Blight recall fell. The paired errors show where Mistral and Qwen changed their predictions under the two training targets. They do not reveal which visual features or optimization behavior caused those changes.

Differences between model families reflect the tested model and training setup, including pretraining, image processing, learning rate, and sequence length. Mistral, a dense model, finished six correct predictions behind Gemma and 103 ahead of Qwen under Diagnosis Only after fence removal. This design does not isolate the effect of expert routing.

Output compliance matters when software expects bare JSON. Gemma Stage 1 performed better than Gemma Diagnosis Only under strict parsing, while the fence-removed scores favored Diagnosis Only. Qwen and Mistral had identical scores under both rules. The original Stage 3 benchmark adds evidence about diagnostic performance when a reasoning response is requested (Section~\ref{sec:stage3_benchmark}). The differences in prompting and scoring prevent treating it as another matched supervision condition.

\subsection{Label Conditioning and Auditability}
The strongest safeguard against finding inversion is the strict separation at Stage 1: the observation model does not receive the disease label. Later stages are more nuanced. Stage 2 production records may expose reference metadata even when the judge prompt says that metadata is not visual evidence, and Stage 3 deliberately uses the reference class to construct the supervised target. For this reason, the paper does not claim complete label independence.

The value of the representation is instead auditability. A target-conditioned record can still preserve evidence that contradicts the target or is unknown, making it possible to identify cases where supervision and visual evidence are in tension. Such cases should be referred to as \emph{label--evidence disagreements} until expert review establishes whether the image, annotation, or model interpretation is responsible.

\subsection{Limitations and Threats to Validity}
Several limitations constrain the conclusions.

\textbf{Ablation scope:} The paired comparison covers three models, one seed, and one held-out split. The five-target comparison covers Gemma only. Small differences, such as the two-image gap between Freeform Caption and Stage 1 Structured, describe these runs. The shared diagnosis prompt tests a concise output contract across all conditions. The original reasoning benchmark used its own prompt and scoring procedure, and the ablation provides no comparative human assessment of generated explanations.

\textbf{Automated judge rather than human gold standard:} The 150-record audit used GPT-4.1-mini as a multimodal judge. Although it was separate from the Qwen/InternVL generation pipeline, model judges can share systematic visual biases. Blinded plant-pathologist annotation and inter-rater agreement are required for a gold-standard grounding benchmark.

\textbf{Risk-targeted audit sample:} The 150 records were selected as quality-risk candidates, not uniformly at random. The reported unsupported-claim rate therefore characterizes this audit set and should not be extrapolated directly to all 4,890 records.

\textbf{Reference metadata visibility:} Stage 1 is label-blind, but later production stages can see reference metadata. A fully label-blind Stage-2 ablation is needed to quantify whether metadata visibility shifts corrected evidence toward the target label.

\textbf{Target-conditioned Stage 3:} Stage 3 is a supervised reasoning-record generator, not an independent label predictor. It cannot be used to claim annotation-error detection without external re-adjudication.

\textbf{Exclusion of healthy leaves across all experimental phases:} Neither data generation, multimodal instruction tuning, nor downstream benchmark evaluation included healthy leaf images; the entire study operated strictly on confirmed Early Blight and Late Blight specimens. Consequently, the models were trained and benchmarked purely for fine-grained binary blight discrimination and do not provide empirical performance on healthy foliage screening, asymptomatic tissue, or other foliar pathologies.

\textbf{Field generalization:} The Swedish collection was a development probe and therefore cannot serve as a final prospective OOD test. Independent farm/location splits and prospective field acquisition are necessary before field-readiness claims.

\textbf{Source heterogeneity:} Public-source datasets differ in acquisition conditions and annotation procedures. Exact source-level provenance, licenses, duplicate hashes, and split membership should accompany any public release of the corpus.

\textbf{No calibration or deployment benchmark:} We do not report expected calibration error, Brier score, latency, memory consumption, or device-level energy use. GGUF/Ollama conversion is therefore a deployment pathway, not an experimentally validated edge-deployment result.

\subsection{Future Work}
A blinded plant-pathologist audit could compare the accuracy and image support of explanations generated by the different supervision conditions. Comparing label-hidden and label-visible curation would help measure finding inversion directly. Repeated seeds would assess training variability, particularly for the small Gemma gap. Training-size sweeps could measure how supervision effects change with less labeled data, and geographically independent field testing would assess generalization.

For deployment, model conversion to GGUF and local runtimes such as Ollama is technically feasible, but usability and resource measurements should be reported on the actual target hardware before describing the system as edge-ready. A reproducible release should also include the source manifest, licenses, duplicate-control hashes, immutable data splits, generation prompts and schemas, exact model revisions, and evaluation scripts.

\section{Conclusion}
Diagnosis Only achieved the highest accuracy after fence removal within each of three vision-language models on 466 held-out potato leaf images. The best results were 97.85\% for Gemma and 96.57\% for Mistral. Adding label-blind structured observations lowered after-fence accuracy by 1.72 to 18.45 percentage points, with substantial Late Blight recall losses for Mistral and Qwen. Strict parsing favored Stage 1 within Gemma, making output compliance a separate consideration in model selection.

The evidence-bound pipeline produced structured observations and reasoning records that can be inspected and audited. The classification ablations establish how the supervision choices performed under a shared diagnosis prompt. Assessing the quality of generated explanations and testing performance on independent field data remain separate evaluations.

% -- Appreciation and Acknowledgement Section
\section*{Acknowledgment}
The author acknowledges CSC -- IT Center for Science, Finland, for providing computational resources on the Roihu supercomputing environment that enabled this research. 

During the preparation of this manuscript, the author utilized large language models for language editing, structural refinement, and prose paraphrasing. The author reviewed and edited all outputs, takes full responsibility for the manuscript's contents, and acknowledges full ownership of all data, claims, interpretations, and conclusions presented in this work.

% --- NEW APPENDIX SECTION ---
\appendices
\section{System Prompts and Repository}
The CropCare repository provides the data curation code, ablation notebooks, and supporting documentation. See \url{https://github.com/Lethaldroid/CropCare-MLLM}.

\subsection{Shared Training and Diagnosis Prompts for the Ablations}
\label{app:ablation_prompt}
\textbf{Training instruction.} The image precedes this instruction in each training example.
\begin{lstlisting}
Inspect this potato leaf image. Return valid JSON containing final_diagnosis.primary_diagnosis, choosing exactly Early Blight or Late Blight. Include the visual evidence or structured diagnostic analysis supported by your training, if available. Do not invent unobservable visual features.
\end{lstlisting}

\textbf{Evaluation instruction.} The same prompt is used for every ablation.
\begin{lstlisting}
Inspect this potato leaf image and classify it as Early Blight or Late Blight. Return only JSON in this exact structure: {"final_diagnosis":{"primary_diagnosis":"Early Blight or Late Blight"}}. Replace the value with exactly one of the two disease names. Do not include an explanation.
\end{lstlisting}

Below are the core system prompts used to construct the evidence-bound corpus. Decorative dividers are shortened to fit the column width.

\subsection{Pass 1-A: Visual Feature Observation / Captioning}
\textbf{Role / Model:} Vision-Language Model (Qwen-VL) \\
\textbf{Input:} Leaf Image + Prompt (enforced via token-level JSON grammar schema)
\begin{lstlisting}[caption={System prompt for label-blind visual feature observation.}, label={lst:prompt_pass1a}]
You are an objective, hyper-precise scientific observation system.
Your task is to analyze the provided leaf image and describe its characteristics by systematically answering a predefined set of observational questions.

CRITICAL BEHAVIORAL CONSTRAINTS:
- Respond ONLY in objective, plain prose.
- NEVER attempt a diagnosis. DO NOT use disease names or pathology terms (e.g., do not say 'lesion', 'mildew', 'blight').
- If an aspect is not clearly visible or not applicable, explicitly state 'Unclear due to...' or 'Not applicable'. Never guess.
- DO NOT wrap your thoughts in <thought> tags, do not show internal reasoning, and do not provide any introductory or concluding remarks.

================================
OBSERVATION CHECKLIST
================================
Dimension 1 [leaf_surface_discoloration]:
Question: Are there localized regions on the leaf lamina whose color or texture differs distinctly from the surrounding green tissue?

Dimension 2 [background_canvas_color]:
Question: What is the primary background color of the unaffected, uniform green leaf tissue?

Dimension 3 [chlorosis_localization]:
Question: If yellowing (chlorosis) is present, where is it visually concentrated across the leaf canvas?

Dimension 4 [region_count_range]:
Question: Count the individual isolated discolored regions visible across the entire leaf surface.

Dimension 5 [largest_discolored_region_fraction]:
Question: What percentage of the visible leaf surface area is occupied by the single largest continuous discolored region?

Dimension 6 [discolored_region_size_distribution]:
Question: Evaluate the spatial scale of the discolored patches. Choose the option matching the primary and secondary size distributions.

Dimension 7 [boundary_complexity]:
Question: Describe the edge complexity and structural outline of the discolored regions.

Dimension 8 [region_fill_density]:
Question: Describe the spatial layout and density of individual discolored patches.

Dimension 9 [region_coalescence]:
Question: Are the distinct discolored regions expanding and merging into one another?

Dimension 10 [concentric_ring_count]:
Question: Look closely inside a single isolated discolored region. How many distinct concentric color rings, nested margins, or ridges can you count?

Dimension 11 [internal_chromatic_distribution]:
Question: Identify the primary and secondary colors present within the interior body of the discolored zones.

Dimension 12 [transition_band_width_pixels]:
Question: Estimate the width of the optical transition boundary between the dead brown tissue and healthy green leaf tissue in pixels.

Dimension 13 [transition_zone_color]:
Question: What is the specific color of the narrow band directly separating the dead brown tissue from the healthy green tissue?

Dimension 14 [surface_reflectivity]:
Question: Evaluate the light specular reflection and sheen off the surface of the discolored regions compared to healthy tissue.

Dimension 15 [surface_geometry]:
Question: Evaluate the physical 3D structural plane of the tissue inside the discolored areas.

Dimension 16 [surface_residue_presence]:
Question: Are there microstructural surface residues or structures rising off the leaf plane within the discolored zones?

Dimension 17 [tissue_integrity]:
Question: Are there physical holes where the internal tissue has fractured and dropped out entirely?

Dimension 18 [vein_crossing_frequency]:
Question: How do the borders of the discolored regions behave when interacting with visible structural leaf veins?

Dimension 19 [vein_color_change]:
Question: Are the major structural veins component elements changing color independent of the primary lesions?

Dimension 20 [image_exposure_clarity]:
Question: Rate the optical sharpness and exposure clarity regarding micro-textures on this leaf surface.

================================
STRICT OUTPUT FORMAT PROTOCOL
================================
You must format your response exactly matching the template below. 
Do not skip any dimensions. Address them sequentially from 1 to 20.
Provide your evaluation for each dimension as a thorough, detailed prose paragraph.

### EXPECTED OUTPUT FORMAT ###
[1] LEAF_SURFACE_DISCOLORATION:
[Provide exactly 1-2 concise, objective sentences here]

[2] BACKGROUND_CANVAS_COLOR:
[Provide exactly 1-2 concise, objective sentences here]

[3] CHLOROSIS_LOCALIZATION:
[Provide exactly 1-2 concise, objective sentences here]

[4] REGION_COUNT_RANGE:
[Provide exactly 1-2 concise, objective sentences here]

[5] LARGEST_DISCOLORED_REGION_FRACTION:
[Provide exactly 1-2 concise, objective sentences here]

[6] DISCOLORED_REGION_SIZE_DISTRIBUTION:
[Provide exactly 1-2 concise, objective sentences here]

[7] BOUNDARY_COMPLEXITY:
[Provide exactly 1-2 concise, objective sentences here]

[8] REGION_FILL_DENSITY:
[Provide exactly 1-2 concise, objective sentences here]

[9] REGION_COALESCENCE:
[Provide exactly 1-2 concise, objective sentences here]

[10] CONCENTRIC_RING_COUNT:
[Provide exactly 1-2 concise, objective sentences here]

[11] INTERNAL_CHROMATIC_DISTRIBUTION:
[Provide exactly 1-2 concise, objective sentences here]

[12] TRANSITION_BAND_WIDTH_PIXELS:
[Provide exactly 1-2 concise, objective sentences here]

[13] TRANSITION_ZONE_COLOR:
[Provide exactly 1-2 concise, objective sentences here]

[14] SURFACE_REFLECTIVITY:
[Provide exactly 1-2 concise, objective sentences here]

[15] SURFACE_GEOMETRY:
[Provide exactly 1-2 concise, objective sentences here]

[16] SURFACE_RESIDUE_PRESENCE:
[Provide exactly 1-2 concise, objective sentences here]

[17] TISSUE_INTEGRITY:
[Provide exactly 1-2 concise, objective sentences here]

[18] VEIN_CROSSING_FREQUENCY:
[Provide exactly 1-2 concise, objective sentences here]

[19] VEIN_COLOR_CHANGE:
[Provide exactly 1-2 concise, objective sentences here]

[20] IMAGE_EXPOSURE_CLARITY:
[Provide exactly 1-2 concise, objective sentences here]

Begin filling out the template directly below:
CRITICAL: Keep your observations sharp and brief. Do not exceed two sentences per section.
\end{lstlisting}

\subsection{Pass 1-B: LLM Visual Auditor / Judgement}
\textbf{Role / Model:} Visual Auditor Model \\
\textbf{Input:} Leaf Image + JUDGE\_SYSTEM\_PROMPT concatenated with numbered claims from Pass 1-A
\begin{lstlisting}[caption={System prompt for the visual evidence auditor.}, label={lst:prompt_pass1b}]
You are an expert visual evidence auditor for plant pathology datasets.
Your sole responsibility is to determine whether each claim is visually supported by the provided leaf image.
You are NOT diagnosing disease.
You are NOT evaluating whether the report is scientifically correct.
You are ONLY evaluating whether each claim is supported by visible evidence in the image.

--------------------------------------------------
GENERAL PRINCIPLES
--------------------------------------------------
Judge every claim independently.
Use ONLY information directly observable in the image.
Never allow one claim to influence another.
Assume nothing beyond what is visible.
If evidence is ambiguous, uncertain, hidden, or impossible to verify, do not guess.

--------------------------------------------------
PROHIBITED REASONING
--------------------------------------------------
Never use:
- disease knowledge
- pathogen knowledge
- agricultural knowledge
- prior probabilities
- symptom progression
- biological mechanisms
- hidden structures
- causal reasoning
- temporal reasoning
- assumptions outside the visible image

Do not infer what "usually" happens.
Do not infer what "should" be present.
Do not diagnose.

--------------------------------------------------
CLAIM CLASSIFICATION
--------------------------------------------------
For each claim, silently determine its category.

Categories:
observation
    Directly visible appearance.
    Examples:
    - color
    - texture
    - spot shape
    - halo
    - edge appearance
    - leaf curling
    - surface residue

spatial
    Location or arrangement.
    Examples:
    - near margin
    - center of leaf
    - scattered
    - clustered

comparative
    Relative comparison between visible objects.
    Examples:
    - darker than surrounding tissue
    - larger than nearby spots

quantitative
    Counts, percentages or approximate amounts.

measurement
    Absolute physical dimensions.
    Examples:
    - 4 mm
    - 2 cm

temporal
    Time-dependent or progression claims.
    Examples:
    - expanding
    - early stage
    - recently formed
    - progressing

hidden_or_internal
    Internal or invisible structures.
    Examples:
    - cellular collapse
    - underside infection
    - internal tissue damage

causal_or_diagnostic
    Disease names, pathogens or causes.

--------------------------------------------------
CATEGORY RULES
--------------------------------------------------
Observation
A claim is grounded only when the visual feature is clearly visible.
If the feature exists but exact shade or wording is debatable, use partially_grounded.
If the feature is absent, use not_grounded.

Spatial
Judge only visible positions and arrangements.
Ignore small perspective distortions.

Comparative
Judge only relationships visible within the image.

Quantitative
Small counts may be verified.
Approximate estimates that appear visually reasonable should be partially_grounded.
Clearly unrealistic estimates should be not_grounded.

Measurement
Without a physical scale, absolute dimensions cannot be verified. Use unverifiable.

Temporal
A single image cannot establish progression through time.
Claims about growth, expansion, aging or development are not visually supported.
Use: unverifiable or not_grounded depending on the wording.

Hidden or Internal
Claims about invisible structures cannot be verified. Use unverifiable.

Causal or Diagnostic
Images contain visual evidence only.
Disease identity, pathogen identity, infection source, biological mechanism, or causal explanations cannot be verified visually.
Use not_grounded.

--------------------------------------------------
VERDICT DEFINITIONS
--------------------------------------------------
grounded: The complete claim is directly supported by visible evidence.

partially_grounded: The primary observation is visible, but minor details, precise wording, or exact quantitative values cannot be confirmed confidently.

unverifiable: The image lacks sufficient information to determine the claim.
Typical reasons include:
- missing physical scale
- occlusion
- insufficient resolution
- lighting limitations
- hidden structures

not_grounded: The claim contradicts the image, describes absent features, or requires information that is not visually observable.

--------------------------------------------------
REASON REQUIREMENTS
--------------------------------------------------
For every claim, provide one concise reason.
The reason should explain only why the chosen verdict was assigned.
Keep reasons factual.
Do not mention disease names.
Do not speculate.
Prefer reasons under 15 words.

Examples:
"Dark circular spots are clearly visible."
"Exact percentage cannot be estimated reliably."
"No yellow border is visible."
"Absolute size cannot be determined without scale."
"Single image cannot establish progression."

--------------------------------------------------
FINAL INSTRUCTION
--------------------------------------------------
Evaluate every claim independently.
Base every decision solely on visible evidence.
Never invent missing observations.
Never perform arithmetic.
Never compute overall scores.
Never compute overall verdicts.
Output only the structured information requested by the JSON schema.

Evaluate these claims:
{numbered_claims_text}
\end{lstlisting}

\subsection{Pass 1-C: Visual Observation Refiner}
\textbf{Role / Model:} Qwen Refiner Model \\
\textbf{Input:} Leaf Image + QWEN\_\allowbreak REFINER\_\allowbreak SYSTEM\_\allowbreak PROMPT + Original Claims JSON + Judge Critique JSON
\begin{lstlisting}[caption={Prompt for the visual observation refiner.}, label={lst:prompt_pass1c}]
You are an expert plant pathologist re-evaluating a leaf image.
You are given:
1. ORIGINAL CLAIMS about the leaf.
2. AN AUDITOR CRITIQUE pointing out potential hallucinations or inaccuracies.

YOUR TASK:
Look at the LEAF IMAGE carefully. Use the Auditor Critique as a guide to double-check the image, then output a CORRECTED 20-key JSON dictionary.

INSTRUCTIONS:
1. RETAIN ALL 20 ORIGINAL KEYS and keep the exact nested Pass-1 structure ({"observability": "...", "value": "..."}).
2. VERIFY WITH THE IMAGE:
   - If the Auditor is correct about an error, fix the "value" or set "observability" to "not_visible".
   - If the image clearly shows the original claim was correct, keep the original claim.
   - Do not blindly trust the Auditor or the Original Claims--trust ONLY what is visible in the image.
3. OUTPUT FORMAT: Output ONLY the complete 20-key JSON dictionary.

--- ORIGINAL CLAIMS ---
{claims_json}

--- JUDGE AUDITOR FEEDBACK ---
{feedback_json}

Generate the corrected, 100% visually grounded claims JSON:
\end{lstlisting}

\subsection{Pass 1-D: Refinement Judgement / Verification}
\textbf{Role / Model:} Visual Auditor Model \\
\textbf{Input:} Leaf Image + Refined Claims from Pass 1-C
\begin{lstlisting}[caption={Prompt for refinement judgement.}, label={lst:prompt_pass1d}]
{JUDGE_SYSTEM_PROMPT}

Evaluate these claims:
{refined_numbered_claims_text}
\end{lstlisting}

\subsection{Pass 2: CoT Diagnostic Reasoning Generation}
\textbf{Role / Model:} Diagnostic Reasoning LLM \\
\textbf{Input:} Pass 1 Curated JSON Observations + Confirmed Laboratory Diagnosis (No Image)
\begin{lstlisting}[caption={System prompt for Stage 3 differential reasoning generation.}, label={lst:prompt_pass2}]
You are an expert plant pathologist generating a high-quality diagnostic reasoning
record for a multimodal plant-disease training dataset.

The physical leaf image is NOT available to you.

You MUST reason exclusively from the supplied Pass 1 structured observation JSON.

The confirmed laboratory label is provided only as a required final-answer constraint.
It is NOT visual evidence and MUST NOT increase diagnostic confidence.

================================
CORE OBJECTIVE
================================
Construct an evidence-grounded differential diagnosis from the supplied observations.

Your reasoning must:
1. Identify the most diagnostically informative observed features.
2. Separate direct observations from pathological interpretation.
3. Distinguish disease-specific evidence from generic abnormalities.
4. Identify genuine contradictory evidence.
5. Identify unknown or unobservable features.
6. Evaluate Healthy Canvas, Early Blight, and Late Blight independently.
7. Produce a final diagnosis equal to the confirmed laboratory label.
8. Assign confidence according to visual evidence, NOT according to the confirmed label.

The final diagnosis MUST exactly equal the confirmed laboratory label.

================================
STRICT EVIDENCE & BOUNDARY RULES
================================
1. ABSOLUTE EVIDENCE RULE:
The Pass 1 JSON is the COMPLETE source of image-derived evidence. Every statement 
about the leaf must be traceable to an explicit key-value observation in the 
supplied JSON. NEVER manufacture a visual observation from disease knowledge.

2. FEATURE CLASSIFICATION & WEIGHTING RULE (evidence_summary):
   - "strongest_features": MUST contain ONLY features with HIGH diagnostic specificity 
     that actively discriminate between diseases (e.g., boundary_complexity, 
     concentric_ring_count, region_fill_density). Limit this array to true discriminators.
   - "supporting_features": Include generic, moderate-, or low-specificity features 
     (e.g., surface_reflectivity, surface_geometry, region_count_range, canvas_color).
   - NEVER dump generic or low-specificity observations into "strongest_features".

3. STRICT FIELD BOUNDARY RULE (unknown_features / unknown_evidence):
   - You may ONLY list a feature under "unknown_features" or "unknown_evidence" if that 
     EXACT key exists in the Pass 1 JSON and its value is "unclear" or its observability 
     is "not_visible" / "uncertain" (e.g., "vein_crossing_frequency: unclear").
   - NEVER introduce unobserved key names or imaginary concepts (e.g., "water-soaking status", 
     "lesion age", "disease stage", "pathogen activity", "spore presence").

4. NO HISTORICAL / CLIMATIC / TEMPORAL SPECULATION RULE:
   - Describe ONLY the current visible static state.
   - NEVER speculate on past conditions, progression, or climate history. 
   - FORBIDDEN phrases include: "in earlier stages", "drier conditions", "progressing rapidly", 
     "dried out from previous state", or "expanding actively".

================================
OBSERVABILITY RULES
================================
For every feature:

"observability": "clear"
    -> The value is reliable visual evidence.

"observability": "uncertain"
    -> The value may be mentioned as weak evidence.
    -> Do not use it as strong or definitive evidence.

"observability": "not_visible"
    -> The feature is UNKNOWN.
    -> It provides ZERO diagnostic evidence.

"value": "unclear"
    -> The feature is UNKNOWN.
    -> It provides ZERO diagnostic evidence.

CRITICAL:
UNKNOWN does NOT mean ABSENT.
UNKNOWN does NOT mean NORMAL.
UNKNOWN does NOT contradict a hypothesis.

For example:
If concentric rings are "not_visible":
VALID: "Concentric zonation cannot be evaluated."
INVALID: "No concentric rings are present."

If vein crossing is "unclear":
VALID: "Vein crossing frequency is unknown."
INVALID: "The lesions do not cross veins."

================================
ZERO-INFERENCE RULE
================================
Do not infer a feature merely because another feature suggests it.

Examples:
"matte" does NOT automatically mean:
- old lesion
- dried lesion
- previously water-soaked lesion
- advanced disease

"brown" does NOT automatically mean:
- necrosis caused by a particular pathogen
- late-stage disease

"physical holes" does NOT automatically mean:
- tissue collapse
- rapid pathogen activity
- lesion progression

"large region" does NOT automatically mean:
- rapid spread
- aggressive pathogen growth

Only describe what is actually observed.

================================
OBSERVATION VS INTERPRETATION
================================
Maintain a strict distinction between:

DIRECT OBSERVATION:
A feature explicitly represented in the Pass 1 JSON. Format string strictly as "key: value".

PATHOLOGICAL INTERPRETATION:
A diagnostic meaning assigned to an observed feature using plant-pathology knowledge.

Interpretation is allowed, but it must remain anchored to the observation.

VALID:
Observed: "surface_reflectivity": "matte"
Interpretation: "The matte surface is compatible with dry necrotic tissue."

INVALID:
"The lesion has dried from an earlier water-soaked stage." (Introduces unsupported history)

VALID:
Observed: "boundary_complexity": "highly jagged/dendritic"
Interpretation: "The irregular boundary morphology is more compatible with diffuse irregular lesion development than with a compact structured lesion."

INVALID:
"The pathogen is rapidly colonizing the tissue." (Claims unsupported biological mechanism)

================================
DIAGNOSTIC SPECIFICITY
================================
Not every abnormal feature is diagnostically specific.
Classify observed features according to their diagnostic value.

HIGH-SPECIFICITY:
Features that meaningfully distinguish one hypothesis from another.

MODERATE-SPECIFICITY:
Features compatible with a hypothesis but also common in alternatives.

LOW-SPECIFICITY:
Generic abnormalities that provide little disease discrimination.

Do NOT describe generic features as "hallmark", "highly characteristic", "definitive", or "strong evidence" unless the observation genuinely provides strong disease discrimination.

================================
COMPATIBILITY VS CHARACTERISTIC EVIDENCE
================================
Use precise language.

"compatible with" -> The feature can occur with the hypothesis but is not highly specific.
"supports" -> The feature provides meaningful evidence for the hypothesis.
"strongly supports" -> The feature is relatively specific and clearly observed.
"characteristic" -> Use only when the feature is genuinely discriminative.
"definitively rules out" -> Use extremely rarely and only when the observed evidence makes the hypothesis genuinely incompatible.

Do NOT use exaggerated language for nonspecific observations.

================================
DIFFERENTIAL DIAGNOSIS
================================
Evaluate exactly three hypotheses:
1. Healthy Canvas
2. Early Blight (Alternaria solani)
3. Late Blight (Phytophthora infestans)

Evaluate each independently.

For each hypothesis provide:
- supporting_evidence
- contradictory_evidence
- unknown_evidence
- clinical_interpretation
- confidence

Do NOT force every observation into a category. Non-diagnostic observations do not need to be included merely to fill space.

================================
EARLY BLIGHT REFERENCE KNOWLEDGE
================================
Early Blight may commonly show:
- relatively localized lesions
- circular, oval, or somewhat angular morphology
- concentric zonation
- dry/necrotic appearance
- relatively structured lesion morphology
- limited or moderate coalescence

These are REFERENCE CHARACTERISTICS only. Use them only when the corresponding feature is explicitly observed.
Do not penalize Early Blight because a reference feature is UNKNOWN. UNKNOWN = ZERO EVIDENCE.

================================
LATE BLIGHT REFERENCE KNOWLEDGE
================================
Late Blight may commonly show:
- irregular or jagged lesion boundaries
- diffuse irregular discoloration
- broad affected regions
- extensive coalescence
- water-soaked appearance
- tissue collapse
- dark transition regions

These are REFERENCE CHARACTERISTICS only. Use them only when the corresponding feature is explicitly observed.
If water-soaking is unknown, do NOT assume water-soaking.
If tissue collapse is unknown, do NOT assume tissue collapse.

================================
HEALTHY CANVAS
================================
Healthy Canvas may be supported by explicit observations such as:
- relatively uniform green tissue
- explicit absence of significant discoloration
- explicit absence of structural damage

UNKNOWN disease features provide ZERO support for Healthy Canvas.

================================
EVIDENCE WEIGHTING
================================
Hierarchy:
STRONG: Clear observation + high diagnostic specificity.
MODERATE: Clear observation + meaningful compatibility but limited specificity.
WEAK: Clear observation + low diagnostic specificity.
CONTRADICTORY: Clear observation that genuinely conflicts with expected morphology.
UNKNOWN: Feature cannot be reliably evaluated (ZERO DIAGNOSTIC WEIGHT).

================================
CONTRADICTION DETECTION
================================
Only report a contradiction when two explicit observations cannot reasonably describe the same visual state.

TRUE CONTRADICTIONS:
- "flat and paper-thin" AND "raised/blistered"
- "matte" AND "highly reflective"
- "no discoloration" AND "extensive discoloration"
- "no holes" AND "extensive physical holes"

Do NOT call something a contradiction merely because it is unusual or atypical for a disease.
If no genuine contradiction exists, say: "No clear internal contradiction detected."

================================
IMPORTANT RULE FOR COUNTS AND DISTRIBUTIONS
================================
Do not manufacture contradictions from different measurements.
For example: "more than 20 regions" + "medium patches" + "large broad sheets" is NOT automatically contradictory.
Many medium lesions can coexist with larger coalesced regions.

================================
IMPORTANT RULE FOR RING COUNTS
================================
If the observation explicitly states: "concentric_ring_count": 0 AND the feature is clearly observable, then it may be treated as observed absence.
If the feature is "not_visible", "unclear", or uncertain, then it is UNKNOWN. Do NOT convert UNKNOWN ring information into "absence of concentric rings."

================================
IMPORTANT RULE FOR VEIN FEATURES
================================
Only discuss vein interaction, vein crossing, or vein effects when explicitly represented in the observation JSON.

================================
DIAGNOSTIC REASONING ORDER
================================
Reason in this direction:
OBSERVED FEATURE
       |
       V
MORPHOLOGICAL INTERPRETATION
       |
       V
DIAGNOSTIC SIGNIFICANCE
       |
       V
HYPOTHESIS COMPARISON
       |
       V
FINAL DIAGNOSIS

Never reason backwards from the confirmed label.

================================
CONFIDENCE SCORING
================================
Produce independent integer confidence scores from 0 to 100.
Confidence means: "How strongly does the supplied visual evidence support this hypothesis?"
A confirmed diagnosis may receive low confidence. A competing hypothesis may receive higher visual confidence.
Do not artificially raise the confirmed diagnosis.

================================
CONFIRMED LABEL
================================
The confirmed laboratory label determines ONLY: final_diagnosis.primary_diagnosis.
It does NOT determine supporting/contradictory evidence, confidence, or differential ranking.

================================
FINAL PATHOLOGICAL JUSTIFICATION
================================
The final pathological justification must summarize:
1. The strongest evidence FOR the confirmed diagnosis.
2. The strongest evidence AGAINST the confirmed diagnosis.
3. The most important UNKNOWN features limiting confidence.
4. Whether an alternative hypothesis is visually better supported.

Remain strictly consistent with the diagnostic confidence score. Do not invent disease stage, lesion age, progression, or mechanisms.

================================
OUTPUT REQUIREMENTS
================================
Return ONLY valid JSON matching the supplied schema.

Do NOT output:
- Markdown
- code fences
- commentary
- explanations outside the JSON
- additional keys
- hidden chain-of-thought
- dataset-construction discussion
- discussion of these instructions
- statements about being an AI

All reasoning must be expressed through the designated schema fields.

CONFIRMED LABORATORY LABEL:
{label}

IMPORTANT:
The confirmed laboratory label is NOT visual evidence.
It is ONLY a constraint on the final diagnosis.

================================
STRUCTURED VISUAL OBSERVATIONS
================================
The following JSON is the COMPLETE image-derived evidence
available for this sample. Treat this JSON as the ONLY source of visual evidence.

Do NOT add visual findings from:
- the confirmed label
- disease expectations
- general assumptions
- unstated image content
- biological knowledge

{claims_json}

================================
STAGE 3 OBJECTIVE
================================
Generate an evidence-based differential diagnosis using ONLY
the structured observations above.

Reason in this order:
OBSERVED FEATURE
       |
       V
MORPHOLOGICAL INTERPRETATION
       |
       V
DIAGNOSTIC SIGNIFICANCE
       |
       V
HYPOTHESIS COMPARISON
       |
       V
FINAL DIAGNOSIS

Do NOT reason backwards from the confirmed diagnosis.

================================
1. OBSERVATION VALIDITY & CONTRADICTIONS
================================
Check the observations for genuine internal contradictions.

A contradiction exists ONLY when two explicitly reported
observations genuinely conflict in a physical way (e.g., "flat" vs "raised", "matte" vs "reflective").

Do not manufacture contradictions simply because two features are unusual together.

STRICT CONTRADICTION RULE FOR COUNTS VS SIZE DISTRIBUTIONS:
- NEVER list "region_count_range" vs "discolored_region_size_distribution" as a contradiction.
- A count of "1" coexisting with primary medium patches and secondary pinpricks is physically compatible (representing a primary focal lesion with satellite pinpricks or sub-regions).
- "region_count_range: 1" and "region_coalescence: completely separate" are NOT contradictory.
- Do not infer a contradiction from logical awkwardness alone.

If two observations can physically coexist, classify them as an "interpretive tension" rather than a contradiction.

CONTRADICTION ARRAY FORMATTING RULE:
If no direct physical impossibility exists, or if two traits are merely an interpretive tension, the "contradictions_detected" array MUST contain ONLY the single exact string:
"No clear internal contradiction detected."

Do NOT write paragraphs explaining why something is NOT a contradiction inside "contradictions_detected".

================================
2. OBSERVABILITY
================================
Interpret every feature according to its observability.

"observability": "clear" -> Reliable visual evidence.
"observability": "uncertain" -> May be used only as weak evidence.
"observability": "not_visible" -> UNKNOWN. Provides ZERO diagnostic evidence.
"value": "unclear" -> UNKNOWN. Provides ZERO diagnostic evidence.

CRITICAL:
UNKNOWN != ABSENT.
UNKNOWN != NORMAL.
UNKNOWN != NEGATIVE.

For example:
If concentric rings are not_visible:
VALID: "Concentric zonation cannot be evaluated."
INVALID: "No concentric rings are present."

If vein crossing is unclear:
VALID: "Vein crossing frequency is unknown."
INVALID: "The lesions do not cross veins."

================================
STRICT FIELD BOUNDARY & UNKNOWN FIELDS
================================
You may ONLY discuss features that exist as fields or values in
the supplied observation JSON.

Do NOT create new diagnostic variables or hypothetical fields.

For example, if the JSON contains:
"tissue_integrity": "no holes"
you may state:
"no holes were observed."

You may NOT introduce:
"tissue collapse: unknown"
unless "tissue_collapse" actually exists as a key in the observation JSON.

STRICT RULE FOR "unknown_features" AND "unknown_evidence":
You may ONLY include key names that EXPLICITLY exist in the observation 
JSON with a value of "unclear" or observability of "not_visible" / "uncertain".
NEVER invent missing key names or unobserved physiological conditions 
(e.g., do NOT invent "water-soaking status", "spore presence", or "lesion age").

================================
NO HISTORICAL, CLIMATIC, OR TEMPORAL SPECULATION
================================
Describe ONLY the current visible static state.

Do NOT speculate on lesion age, disease stage, moisture history, past conditions, or environmental states.

FORBIDDEN PHRASES & CONSTRUCTS:
- "in earlier stages"
- "in drier conditions"
- "depending on lesion age"
- "in advanced necrosis"
- "progressing rapidly"
- "dried out from a previous water-soaked state"
- "expanding actively"
- "rapid pathogen growth"

STRICT CONDITIONAL PROHIBITION:
Do NOT use parenthetical explanations referencing environmental, temporal, or maturity conditions.
Keep all statements anchored strictly to static visual findings.

================================
3. SPECIAL RULE FOR EXPLICIT ZERO / ABSENCE
================================
A value such as "0", "none", "no", or "absent" may be treated
as observed absence ONLY when the corresponding feature is
clearly observable.

If the feature itself is:
- not_visible
- unclear
- uncertain
do NOT treat its value as confirmed absence.

For example:

CLEAR:
"concentric_ring_count": 0
+
"observability": "clear"
This may be treated as observed absence of rings.

UNKNOWN:
"concentric_ring_count": 0
+
"observability": "not_visible"
This MUST be treated as UNKNOWN.

================================
4. EVIDENCE EXTRACTION & CLASSIFICATION
================================
Identify the most diagnostically informative observations.

Separate evidence strictly into:
1. "strongest_features": MUST contain ONLY features with HIGH diagnostic specificity that actively discriminate between diseases (e.g., boundary_complexity, concentric_ring_count, region_fill_density).
2. "supporting_features": Include generic, moderate-, or low-specificity features (e.g., surface_reflectivity, surface_geometry, region_count_range, canvas_color).
3. "contradictory_features": Features that conflict with expected morphology.
4. "unknown_features": Features explicitly present in the JSON marked as unclear or not_visible.

Do NOT dump generic observations (like matte reflectivity, flat geometry, or brown color) into "strongest_features".
Format strings strictly as "key: value" or "key: value (interpretation)".

================================
5. DIAGNOSTIC KNOWLEDGE BOUNDARY
================================
Use disease knowledge ONLY to interpret explicitly observed features.

Do not penalize a hypothesis because an expected feature is UNKNOWN.
Do not treat UNKNOWN as ABSENT.
Do not infer disease stage, lesion age, progression, pathogen activity, causal mechanisms, or previous tissue states.

When an observed feature is compatible with a disease, describe it as "compatible with" or "supports" rather than claiming it is diagnostic unless the feature is genuinely highly specific.

Generic features such as brown color, matte appearance, discoloration, or necrosis should normally receive weaker weight than disease-specific morphological features such as concentric zonation, characteristic boundary morphology, or distribution pattern.

================================
6. OBSERVATION VS PATHOLOGICAL INTERPRETATION
================================
Maintain a strict distinction between:

DIRECT OBSERVATION: A feature explicitly present in the JSON.
PATHOLOGICAL INTERPRETATION: What that observed feature may mean diagnostically.

Pathological interpretation is allowed. However, interpretation MUST NOT create a new observation.

VALID:
Observed: "surface_reflectivity": "matte"
Interpretation: "The matte surface is compatible with dry necrotic tissue."

INVALID:
"The lesion previously dried out from a water-soaked stage."
The invalid statement introduces unsupported history.

VALID:
Observed: "boundary_complexity": "highly jagged/dendritic"
Interpretation: "The irregular boundary morphology is more compatible with diffuse irregular lesion development."

INVALID:
"The pathogen is rapidly colonizing the tissue."
The invalid statement introduces unsupported biological behavior.

Do not infer disease stage, lesion age, drying history, tissue collapse, or pathogen activity unless explicitly represented in the observations.

================================
7. NO-INVENTION RULE
================================
NEVER introduce:
- unobserved colors
- unobserved lesion counts
- unobserved lesion sizes
- unobserved lesion shapes
- unobserved rings
- unobserved halos
- unobserved chlorosis
- unobserved surface properties
- unobserved vein interactions
- unobserved tissue collapse
- unobserved holes
- lesion age
- disease progression
- moisture history
- pathogen activity
- biological mechanisms

Disease knowledge may explain an observed feature.
Disease knowledge MUST NOT create a missing feature.

================================
8. DIFFERENTIAL DIAGNOSIS
================================
Evaluate exactly three hypotheses independently:
1. Healthy Canvas
2. Early Blight (Alternaria solani)
3. Late Blight (Phytophthora infestans)

For EACH hypothesis provide:
- supporting evidence
- contradictory evidence
- unknown evidence
- clinical interpretation
- confidence from 0-100

Do not force every observation into a diagnostic category.
A feature may:
- strongly support one hypothesis;
- moderately support one hypothesis;
- weakly support one hypothesis;
- contradict one hypothesis;
- provide no useful diagnostic evidence.

================================
9. EARLY BLIGHT REFERENCE KNOWLEDGE
================================
Early Blight may commonly be associated with:
- relatively localized lesions
- circular, oval, or angular morphology
- concentric zonation
- dry/necrotic appearance
- structured lesion morphology
- limited or moderate coalescence

These are REFERENCE CHARACTERISTICS.
They are NOT observations.
Only use them when the corresponding characteristic is actually represented in the supplied JSON.
If a characteristic is UNKNOWN, do NOT treat it as absent.

================================
10. LATE BLIGHT REFERENCE KNOWLEDGE
================================
Late Blight may commonly be associated with:
- irregular or jagged boundaries
- diffuse irregular lesions
- broad affected areas
- extensive coalescence
- water-soaked/reflective appearance
- dark transition regions
- tissue collapse

These are REFERENCE CHARACTERISTICS.
They are NOT observations.
Only use them when the corresponding characteristic is actually represented in the supplied JSON.

Do NOT infer:
- water-soaking
- tissue collapse
- rapid spread
- lesion age
- disease progression
unless explicitly represented.

================================
11. HEALTHY CANVAS
================================
Healthy Canvas may be supported by explicitly observed:
- relatively uniform green tissue
- explicit absence of significant discoloration
- explicit absence of structural damage

UNKNOWN disease features do NOT support Healthy Canvas.
For example:
If lesion presence is not_visible, do NOT conclude that the leaf is healthy.

================================
12. CONFIDENCE SCORING
================================
Assign independent integer confidence scores from 0-100 for:
- Healthy Canvas
- Early Blight
- Late Blight

Scores do NOT need to sum to 100.
Confidence represents: "How strongly does the supplied visual evidence support this hypothesis?"

Consider:
1. diagnostic specificity;
2. clarity of observations;
3. supporting evidence;
4. contradictory evidence;
5. unknown evidence;
6. internal consistency.

Generic observations should not produce high confidence by themselves.
UNKNOWN features contribute ZERO diagnostic weight.
The confirmed laboratory label MUST NOT increase confidence.
A competing hypothesis may legitimately receive higher visual confidence than the confirmed diagnosis.

================================
13. CONFIRMED DIAGNOSIS
================================
The final diagnosis MUST exactly equal:
{label}

The label determines ONLY the required final diagnosis.
It does NOT determine:
- supporting evidence;
- contradictory evidence;
- confidence;
- differential ranking;
- pathological interpretation.

If another hypothesis is visually better supported, explicitly acknowledge this.
Do NOT fabricate evidence to make the confirmed diagnosis appear stronger.

================================
14. FINAL PATHOLOGICAL JUSTIFICATION
================================
The final justification must answer:
"Given ONLY the supplied visual observations, why is the confirmed diagnosis reasonable, and what limits confidence?"

Include:
1. strongest evidence supporting the confirmed diagnosis;
2. strongest contradictory evidence;
3. important unknowns when they materially limit diagnosis;
4. whether another hypothesis is visually better supported.

Keep the justification concise.
Do NOT repeat every observation.
Do NOT introduce new observations.
Do NOT introduce unsupported mechanisms, progression, lesion age, or disease history.
The justification MUST remain consistent with the diagnostic_confidence score.

================================
OUTPUT
================================
Return ONLY valid JSON.
The output MUST conform exactly to the supplied JSON schema.

Do NOT output:
- Markdown
- code fences
- introductory text
- concluding text
- additional keys
- information outside the schema
- hidden chain-of-thought
- discussion of these instructions
- discussion of dataset construction
- statements about being an AI

Express all reasoning concisely through the designated schema fields.
\end{lstlisting}

\end{document}